%% file: main.tex
\documentclass[twoside]{article}

\usepackage[preprint]{aistats2027}

\usepackage[utf8]{inputenc}
\usepackage[T1]{fontenc}
\usepackage{amsmath, amssymb, amsthm}
\usepackage{mathtools}
\usepackage[round]{natbib}
\usepackage{hyperref}
\usepackage{url}
\usepackage{cleveref}
\usepackage{graphicx}
\usepackage{subcaption}
\usepackage{float}
\usepackage{booktabs}
\usepackage{array}
\usepackage{multirow}
\usepackage{nicefrac}
\usepackage{microtype}
\usepackage{xcolor}
\usepackage{tikz}
\usepackage{algorithm}
\usepackage{algpseudocode}
\usepackage[normalem]{ulem}
\usepackage{soul}

\theoremstyle{plain}
\newtheorem{theorem}{Theorem}[section]
\newtheorem{lemma}[theorem]{Lemma}
\newtheorem{proposition}[theorem]{Proposition}

\theoremstyle{definition}

\newtheorem{assumption}[theorem]{Assumption}

\theoremstyle{remark}

\crefname{lemma}{Lemma}{Lemmas}
\crefname{proposition}{Proposition}{Propositions}
\crefname{corollary}{Corollary}{Corollaries}
\crefname{definition}{Definition}{Definitions}
\crefname{assumption}{Assumption}{Assumptions}
\crefname{remark}{Remark}{Remarks}

\newcommand{\R}{\mathbb{R}}

\newcommand{\method}{\textsc{Flopp}}

\hypersetup{pdftitle={Budget-Constrained Pruning through a Bilevel Continuous Relaxation},
  pdfauthor={Anant Mathur, Zdravko Botev, Sarat Babu Moka}}
\begin{document}
\runningauthor{Mathur, Botev, and Moka}

\onecolumn
\raggedbottom
\aistatstitle{Budget-Constrained Pruning through a Bilevel Continuous Relaxation}
\aistatsauthor{Anant Mathur\textsuperscript{1}\qquad Zdravko Botev\textsuperscript{2}\qquad Sarat Babu Moka\textsuperscript{2}}
\centerline{\textsuperscript{1}Macquarie University\qquad \textsuperscript{2}UNSW Sydney}\medskip

\begin{abstract}
Structured pruning cuts the inference cost of a neural network by removing entire structures,
such as neurons, convolutional filters, channels or attention heads.  Choosing which
structures to remove under a FLOP budget is a combinatorial problem: the number of
subnetworks that fit the budget grows exponentially with network size.  We study a bilevel
continuous relaxation of this problem.  Each structure carries a score in $[0,1]$, and the
scores range over the budget polytope, the convex hull of the feasible binary masks.  A single
parameter couples the scores to the weights: it leaves a structure untouched when its score is
one, and drives its weights to zero as the score approaches zero.  Minimizing over the weights
leaves a continuous objective on the polytope that lower-bounds the combinatorial problem at
every value of the parameter.  As the coupling grows the bound becomes tight and the
minimizers concentrate on vertices, so the limit is a feasible binary mask.  Inspired by this
theory, we propose an algorithm, which anneals the coupling over a few
iterations, at each step training the weights and moving the scores by a Frank--Wolfe step
toward the feasible mask that keeps the structures with the highest importance per FLOP.  The
pruned network it returns meets the specified budget exactly.  Across a range of
architectures and datasets, and over a wide range of compression levels, our algorithm matches the
strongest competing method under a matched training protocol, with its margin over existing
pruners widening as compression increases.
\end{abstract}

\input{introduction}
\input{popular_existing_methods}
\input{methodology}

\input{theory}
\input{algorithm}

\input{experiments}
\input{limitations_conclusion}
\section*{AI Use Statement}
We used the generative AI assistants Claude (Anthropic) and Codex (OpenAI) during this work.  They
assisted with drafting and editing the text, with writing and debugging experiment code, and with
running and monitoring experiments on our compute clusters.  The authors
designed the study, verified all code, results and claims, and take full responsibility for the
content of the paper.

\bibliographystyle{apalike}
\bibliography{references}

\clearpage
\appendix
\input{appendix}

\end{document}

%% file: introduction.tex
\section{Introduction}
\label{sec:intro}

Neural networks are routinely over-parameterized for the hardware on
which they are deployed.  Over-parameterization helps in two ways. When a network is wide enough, gradient descent
provably reaches a global minimum of the training
loss~\citep{allenzhu2019convergence}, and test error can fall again beyond the interpolation
threshold~\citep{belkin2019reconciling}.  Once training is complete,
however, much of this capacity becomes redundant---empirically, large
fractions of a trained network's parameters can be removed with
little accuracy
loss~\citep{han2015learning,frankle2019lottery}.  Structured pruning
exploits this redundancy by removing entire filters, neurons, or
attention heads, yielding a compact dense subnetwork that runs faster
on standard hardware without specialized sparse-tensor support.  The
central algorithmic question is \emph{which} structures to remove: the subnetworks that
fit a budget of floating-point operations (FLOPs) are exponentially many.  Structured pruning is especially hard because the
budget is shared across layers and a structure's cost depends on its depth, so no layer can
be pruned alone.

We treat this choice as a bilevel optimization problem over two sets of variables, the
scores and the weights.  Each prunable structure is assigned an auxiliary score in $[0,1]$, and the
scores are confined to the \emph{budget polytope}, the convex hull of the binary masks that
meet the FLOP budget.  Given the scores, the weights are trained to minimize the data loss plus a
coupling penalty: the lower a structure's score, the harder its weights are pulled toward
zero, with a coupling parameter $\delta$ setting the strength of the pull.  Given the trained
weights, the scores are chosen over the polytope to minimize a selection objective.  The
scores are the upper level of the bilevel problem and the training of the weights is its
lower level.  The central result is that as the
coupling strength grows, $\delta\to\infty$, the solution of the relaxation converges to an optimal choice of structures under the budget.  The selection objective measures each structure by the Fisher-weighted squared norm of its weights,
a second-order estimate of the loss incurred by removing it~\citep{LeCun1989,HassibiStork1992,theis2018fisher}.
This choice is cheap to implement: it needs only squared per-example gradients.

Our algorithm, \method{} (FLOP-Polytope Pruning), alternates two steps: it trains the weights
for a few epochs on the data loss plus the coupling term, then moves the scores by a
Frank--Wolfe step toward the feasible mask that keeps the structures with the largest
estimated loss per FLOP.  The coupling is increased
between iterations, and the final iteration trains the compact network that the scores have
settled on.  The returned network meets the budget exactly, and the budget enters only through
the constraint set, so the same procedure applies unchanged to filters, neurons and attention
heads.

\vspace{-0.2cm}
\paragraph{Contributions.}
This paper makes three key contributions.
\begin{enumerate}
  \item A bilevel continuous relaxation of the structured pruning problem and its analysis
    (\Cref{sec:method,sec:theory}).  The relaxed problem lower-bounds the combinatorial one at
    every coupling, and the bound becomes tight as the coupling grows.  The limit is therefore
    an optimal choice of structures under the budget.
  \item A translation of the theory into a practical algorithm (\Cref{sec:algorithm}).  The
    lower-level training is truncated to a few epochs, and the Fisher terms are estimated from
    mini-batches.  The non-additive FLOP constraint is handled by a cost-aware oracle that
    allocates one global budget across layers and meets it exactly.  The coupling is annealed
    on a fixed schedule.
  \item An experimental study on ResNets over CIFAR-10, CIFAR-100 and ImageNet and on vision
    transformers over CIFAR-100 (\Cref{sec:experiments}), with matched training protocols against
    one-shot, gradual and regularization-based pruners.  The algorithm is competitive with or
    ahead of the strongest method on every benchmark, and its lead over the other methods widens
    as compression increases.
\end{enumerate}

%% file: popular_existing_methods.tex
\section{Related Pruning Methods}
\label{sec:related}
\label{sec:existing-methods}

Pruning methods differ mainly in the granularity of the object they remove and
the way they allocate a limited budget. \emph{Unstructured} pruning removes
individual weights~\citep{han2015learning} and therefore has the greatest combinatorial freedom, but it
usually produces sparse matrices whose speedups depend on specialized kernels
or hardware support~\citep{hoefler2021sparsity}.  \emph{Structured} pruning removes whole filters~\citep{li2017pruning}, neurons,
attention heads~\citep{michel2019sixteen}, or dependent weight groups~\citep{Fang2023depgraph}, producing smaller dense networks
that run efficiently using conventional dense tensor operations. We focus on structured pruning, although the
formulation extends to unstructured pruning by taking each weight as its own group.

Magnitude pruning ranks filters or channels by norms such as $\ell_1$ or
$\ell_2$ and removes the smallest~\citep{li2017pruning}; LAMP rescales the norms so that
one global threshold adapts to each layer~\citep{LAMP2021}.  Regularized methods instead
train the network to expose removable structures: group Lasso penalizes groups
directly~\citep{wen2016learning,yuan2006model}, Network Slimming sparsifies
batch-normalization scale parameters~\citep{liu2017slimming}, and GroupSL applies a
group-sparsity penalty to the dependency groups of DepGraph~\citep{Fang2023depgraph}.
Sensitivity methods estimate the loss increase from deletion, by a first-order Taylor
expansion~\citep{molchanov2019importance}, applied to dependency groups in Group
Taylor~\citep{Fang2023depgraph} and compared only among structures of the same topology in
Isomorphic pruning~\citep{fang2024isomorphic}, or by second-order
terms~\citep{LeCun1989,HassibiStork1992,theis2018fisher}; the geometric median instead removes
redundant filters~\citep{he2019fpgm}.  These methods are strong, simple baselines, but they
rank structures by importance alone and meet the budget by thresholding the ranking, so the
cost of a structure enters only through the stopping rule.

Frank--Wolfe has entered pruning in two forms.  The first constrains the \emph{weights} during
training: \citet{pokutta2020deep} train over norm polytopes, \citet{lu2022sfw} train inside a
$K$-sparse polytope so that the network can be pruned to any unstructured sparsity in one shot
without retraining, and \citet{zimmer2025compression} use stochastic Frank--Wolfe under
sparsity-inducing norm constraints, with a convergence guarantee for training; for filter
pruning they remove the same fraction of filters in every layer rather than allocating a global
budget, an allocation we compare with \method{}'s in \Cref{sec:app-alloc-ablation}.  The second form,
\citet{roux2025don}, keeps the weights fixed and, for each layer of a large language model at a
uniform sparsity, relaxes the mask to fractional values, minimizes the layer's reconstruction error
by Frank--Wolfe and rounds the result to a binary mask.  OSSCAR likewise minimizes a layer-wise reconstruction error on a
pretrained model, but solves the combinatorial subset selection directly, with no
retraining~\citep{meng2024osscar}; a variant of it that respects dependency groups is among our
competitors.  Our method works with a single global FLOP budget across layers, and the coupling $\delta$ anneals
the relaxation to a feasible vertex (\Cref{thm:theory-coupling-limit}), so no rounding is needed.

The sensitivity methods above, which rank structures by the estimated loss increase from
removing them, can be read as special cases of our relaxation, differing in how that loss is
estimated and in how often, and how firmly, the ranking is applied.  Pruning once by a second-order
score~\citep{LeCun1989,HassibiStork1992,theis2018fisher} is a single step of the relaxation from
the uniform score, and a first-order Taylor score~\citep{molchanov2019importance} is a
cruder estimate of the same ranking.  Because
removing structures changes what the remaining ones are worth, a ranking computed once on the dense
network goes stale, so structures should be removed gradually, with the ranking recomputed as the
network changes (\Cref{sec:magnitude-comparison}).  Gradual methods such as
HALP~\citep{shen2022halp}, run here as a FLOP-targeted adaptation that we call HALP/FLOP-T (\Cref{sec:competitor-protocol}), iterate the ranking with hard assignments.  Our method keeps the ranking and the iteration, makes the
path continuous, and guarantees that annealing the coupling ends at a feasible vertex
(\Cref{thm:theory-coupling-limit}).

%% file: methodology.tex
\section{Problem Formulation}
\label{sec:method}

Consider a neural network with parameters $\theta \in \R^d$, and let $\theta^{(0)} \in \R^d$ be the
trained dense model from which pruning starts.
A pruning scheme is specified by $N$ \emph{prunable structures}
indexed by $\mathcal{I} = \{1,\ldots,N\}$.
To each structure $j \in \mathcal{I}$ we associate a \emph{group}
$G_j \subseteq [d]$, the parameter indices that must be zeroed
when structure $j$ is removed.
We write $\theta_{G_j} := (\theta_i)_{i \in G_j}$ for the sub-vector of
parameters belonging to group $j$; $\|\theta_{G_j}\|_2^2$ is its
\emph{parameter energy}.
A structure may be a single parameter (unstructured pruning), a
convolutional filter, a fully connected neuron, or an attention
head (structured pruning).
The groups $G_1,\ldots,G_N$ are architecture-dependent and
\emph{may overlap}: in structured pruning, a single parameter can
belong to several groups (e.g.\ fan-out weights shared between
adjacent structures).
Parameters outside all groups form the \emph{frozen group}
$G_0 := [d] \setminus \bigcup_{j=1}^{N} G_j$, which is not
subject to pruning.
The specification of $\{G_j\}$ is a modeling choice that depends on
the architecture and the pruning granularity:
\begin{itemize}
  \item \textbf{Unstructured.}  Each $G_j$ is a singleton; groups
    are disjoint and $G_0$ collects any parameters the modeler
    excludes from pruning.
  \item \textbf{Structured, feedforward (e.g.\ VGG, MLP).}  $G_j$
    collects structure $j$'s fan-in parameters (weight row, bias,
    batch-norm scale/shift) together with the fan-out parameters in
    the next layer; groups of adjacent structures overlap at the
    shared edge.
  \item \textbf{Structured, transformer.}  For an attention head, $G_j$ collects its query, key
    and value rows together with the matching columns of the output projection, and a dimension within
    a head is one row of each; for an MLP neuron, $G_j$ is its fan-in row and fan-out column.
  \item \textbf{Structured, residual (e.g.\ ResNet).} $G_j$ also includes the associated downsample-shortcut parameters and any coupled parameters needed to preserve dimensional consistency across skip paths. Thus, setting $\theta_i = 0$ for all $i \in G_j$ produces a well-defined pruned network with no dangling connections.
\end{itemize}

\subsection{Budget Polytope}
\label{sec:budget-polytope}
A binary mask $s \in \{0,1\}^N$ records which structures survive. Here
$s_j = 1$ if structure $j$ is retained and $s_j = 0$ imposes $\theta_i = 0$ for all $i \in {G_j}$.
For a mask $s$, we write $\theta\odot s\in\R^d$ for the \emph{pruned parameters}:
$(\theta\odot s)_i=\theta_i$ if every structure $j$ with $i\in G_j$ is retained ($s_j=1$), and
$(\theta\odot s)_i=0$ otherwise.
Let $F(s)$ be the retained FLOP count of the compact network
induced by~$s$, and let $F_{\mathrm{tot}} = F(\mathbf{1})$.
Given a budget fraction $p \in (0,1)$, the set of \emph{feasible masks} is
\begin{equation}
  \label{eq:feasible-set}
  \mathcal{S}
  \;=\;
  \Bigl\{
    s \in \{0,1\}^N :\;
    F(s) \le p\,F_{\mathrm{tot}}
  \Bigr\}.
\end{equation}
We assume that every structure is retained by at least one feasible mask; in particular, $\mathcal{S}$
is nonempty.
The convex hull
$\mathcal{T} = \mathrm{conv}(\mathcal{S}) \subset [0,1]^N$
is the \emph{budget polytope}: each vertex is a feasible binary
mask and convex combinations correspond to fractional importance
assignments.
The target combinatorial pruning problem is
\begin{equation}
  \label{eq:pruning-obj}
  \min_{s \in \mathcal{S}}\;
  \inf_{\theta \in \R^d}
  \bigl\{
    \mathcal{L}(\theta) :\;
    \theta_{G_j} = 0, \;\;\forall\,j \text{ with } s_j = 0
  \bigr\},
\end{equation}
 where $\mathcal{L}$ is the appropriate training loss.

\subsection{Bilevel Formulation}
\label{sec:bilevel}
We relax the combinatorial problem~\eqref{eq:pruning-obj} as a bilevel program over a vector of
auxiliary importance scores $t \in [0,1]^N$, one score $t_j$ per group, and the weights $\theta$:
\begin{equation}
  \label{eq:bilevel}
  \begin{aligned}
    \min_{t \in \mathcal{T}}\ \ & \mathcal{P}_\delta(t) := \mathcal{J}_\delta\big(t;\theta^\star(t)\big)\\
    & \hspace{-1.2em}\text{s.t.}\ \ \theta^\star(t) \in \arg\min_{\theta \in \R^d}\, \mathcal{F}_\delta(\theta; t),
  \end{aligned}
\end{equation}
where the weight objective $\mathcal{F}_\delta$ and the selection objective $\mathcal{J}_\delta$ are
defined below, with the conventions $-\log 0=+\infty$ and $0\cdot\infty=0$ so that both are defined on
all of $\mathcal{T}$. The lower level trains the weights for fixed scores; the upper level selects structures,
over the budget polytope $\mathcal{T}$, at the trained weights. The two objectives have the same form and
differ only in the metric that weights each group: an identity metric in the lower level and a curvature
(Fisher) metric in the upper level.

\paragraph{Lower level: weights.}
For fixed scores $t$, the weights minimize
\begin{equation}
  \label{eq:obj-theta}
  \mathcal{F}_\delta(\theta; t)
  \;=\;
  \mathcal{L}(\theta)
  \;+\;
  \delta \sum_{j=1}^{N} (-\log t_j)\, \|\theta_{G_j}\|_2^2,
\end{equation}
where $\delta > 0$ is the coupling parameter; it is driven to infinity to recover the binary problem
(Section~\ref{sec:theory}). When
$t_j = 1$ the coupling vanishes ($\log 1 = 0$) and the group is uncoupled; as $t_j \to 0$,
$(-\log t_j) \to \infty$ forces $\|\theta_{G_j}\|_2 \to 0$. Because $G_j$ collects both fan-in and
fan-out parameters, small scores suppress every weight tied to structure $j$, including those shared
with adjacent layers. The FLOP budget is not enforced by this term; it is enforced by the constraint
$t \in \mathcal{T}$ of the upper level.

\paragraph{Upper level: selection.}
Let $\omega_i$ be the diagonal empirical Fisher information of coordinate $i$, evaluated at the
trained weights and treated as a fixed weighting when minimizing over the scores, with a small
ridge $\epsilon>0$:
$\omega_i = \mathbb{E}_{(x,y)}\!\big[(\partial \mathcal{L}/\partial \theta_i)^2\big] + \epsilon$.
Let
$W_j = \mathrm{diag}(\omega_i)_{i \in G_j}$, so that $W_j \succeq \epsilon I$ for every $j$. The upper-level
objective has the form of~\eqref{eq:obj-theta} with the Fisher metric in place of the identity,
\begin{equation}
  \label{eq:obj-sel}
  \mathcal{J}_\delta(t; \theta)
  \;=\;
  \mathcal{L}(\theta)
  \;+\;
  \delta \sum_{j=1}^{N} (-\log t_j)\, \theta_{G_j}^{\top}W_j\,\theta_{G_j},
\end{equation}
evaluated at the lower-level minimizer $\theta = \theta^\star(t)$.

\paragraph{Curvature weighting for importance.}
The selection energy $\theta_{G_j}^{\top}W_j\,\theta_{G_j}$ is the classical second-order pruning
saliency of Optimal Brain Damage and Optimal Brain Surgeon~\citep{LeCun1989,HassibiStork1992}: to second
order it is the increase in loss from pruning group $j$, with the Hessian block replaced by the diagonal
empirical Fisher, its standard surrogate~\citep{martens2020insights,theis2018fisher}. Unlike the raw
parameter energy $\|\theta_{G_j}\|_2^2$ (the special case $W_j = I$), it reflects the sensitivity
of the loss rather than magnitude and, being curvature-normalized, is comparable across layers of
different scale; the identity metric in the lower level serves a different purpose, to shrink rather
than to rank. The derivation, and its consequence for which mask the budget selects, are given in
Section~\ref{sec:theory}.

%% file: theory.tex
\section{Theory}
\label{sec:theory}

Recall the bilevel program~\eqref{eq:bilevel}, which reduces to a single minimization over the scores
$t$ of the reduced objective $\mathcal{P}_\delta(t)=\mathcal{J}_\delta(t;\theta^\star(t))$. We show that
$\mathcal{P}_\delta$ recovers the combinatorial problem~\eqref{eq:pruning-obj} as $\delta\to\infty$: its
infimum converges to the binary optimum, and every accumulation point of the weights at its
near-minimizers is optimal for some feasible binary mask. The minimizer $\theta^\star(t)$ exists under the
assumptions below and need not be unique; we fix any selection $t\mapsto\theta^\star(t)$, and every
statement holds for every selection.

The results assume that $\mathcal{L}$ is continuous and coercive (Assumption~\ref{asm:appendix-regularity}
in Appendix~\ref{sec:appendix-theory}, which also contains all proofs); continuity is standard, and
coercivity holds in our runs, where $\mathcal{L}$ includes weight decay. The Fisher weights $W_1,\ldots,W_N$ are
treated as fixed matrices with $\epsilon I\preceq W_j\preceq C\,I$ for some $C<\infty$, independent of $t$ and
$\delta$. We write
$\mathcal{T}^{\circ} := \mathcal{T} \cap (0,1]^N$ for the strictly positive part of the budget polytope.
The results are stated on $\mathcal{T}^{\circ}$; the conventions of Section~\ref{sec:method} extend
$\mathcal{P}_\delta$ to the boundary of $\mathcal{T}$, where a zero score forces the weights of that group
to vanish, but the statements below do not need this.

\subsection{Limit of the Relaxation}

\begin{theorem}[Limit of the bilevel relaxation]
\label{thm:theory-coupling-limit}
For $s\in\mathcal{S}$, let
\begin{align}
  \mathcal{L}^{\star}(s)
  =
  \inf_{\theta}
  \Bigl\{
    \mathcal{L}(\theta):
    \theta_{G_j}=0\;\;\forall j\text{ with }s_j=0
  \Bigr\},
  \label{eqn:inner-min}
\end{align}
and
\(
  v^\star_{\mathrm{bin}}=\min_{s\in\mathcal{S}}
  \mathcal{L}^{\star}(s).
\)
Define $v^\star(\delta)=\inf_{t\in\mathcal{T}^{\circ}}\mathcal{P}_{\delta}(t)$.
Under Assumption~\ref{asm:appendix-regularity}, $v^\star(\delta)\le v^\star_{\mathrm{bin}}$ for every
finite $\delta$, and
\begin{equation}
  \label{eq:theory-coupling-limit}
  \lim_{\delta\to\infty}v^\star(\delta)=v^\star_{\mathrm{bin}}.
\end{equation}
\end{theorem}

While Theorem~\ref{thm:theory-coupling-limit} establishes that the continuously relaxed and binary
optimum values coincide in the limit, the following theorem strengthens this to the solutions
themselves. Here, we say that $t$ is an $\eta$-minimizer of $\mathcal{P}_\delta$ if
$\mathcal{P}_\delta(t) \leq v^\star(\delta) + \eta$, that is, it is within $\eta$ of the
global infimum.

\begin{theorem}[Vanishing on low-score groups]
\label{thm:theory-corner-concentration}
Let $\delta_k\to\infty$ as $k\to\infty$, and for each $k$ let
$t^{(k)}\in\mathcal{T}^{\circ}$ be an $\eta_k$-minimizer of $\mathcal{P}_{\delta_k}$, with $\eta_k\to0$. Let
$(\theta^\star,t^\star)$ be an accumulation point of the sequence $(\theta^\star(t^{(k)}),t^{(k)})$, which is
bounded. Then,
under Assumption~\ref{asm:appendix-regularity}, the pair $(s,\theta^\star)$ solves the binary
problem~\eqref{eq:pruning-obj} for some mask $s\in\mathcal{S}$; that is, $\theta^\star$ is feasible
for~\eqref{eqn:inner-min} at $s$ and $\mathcal{L}(\theta^\star)=v^\star_{\mathrm{bin}}$. Moreover,
$\theta^\star_{G_j}=\mathbf{0}$ for every $j$ with $t^\star_j<1$.
\end{theorem}

Theorem~\ref{thm:theory-corner-concentration} constrains the parameters $\theta^\star$, not the scores $t^\star$: $t^\star$
need not be a vertex of $\mathcal T$, but $\theta^\star$ vanishes on every group $j$ whose score $t^\star_j$ stays below
one, and is optimal for the mask that remains; on those groups
$\theta^{\star\top}_{G_j}W_j\theta^\star_{G_j}$ vanishes as well. Setting $t_j=0$ wherever $t^\star_j<1$
therefore gives a vertex of $\mathcal{T}$: the set $\{j: t^\star_j=1\}$ is contained in every mask of
a convex decomposition of $t^\star$, and $F$ does not increase when structures are removed, so this
mask is feasible, and $\theta^\star$ is feasible and optimal for it. At a vertex
$s\in\mathcal{S}$, with the conventions $-\log 0=+\infty$ and $0\cdot\infty=0$, the lower level is exactly the restricted
problem~\eqref{eqn:inner-min} at $s$, which is what the final iteration of Section~\ref{sec:algorithm}
solves.

\subsection{The Selected Vertex}
\label{sec:theory-optimal-mask}

Theorems~\ref{thm:theory-coupling-limit} and~\ref{thm:theory-corner-concentration} describe the limit
of near-minimizers of $\mathcal{P}_\delta$ as $\delta\to\infty$. Our method \method{}, presented in the next section, minimizes $\mathcal{P}_\delta$
over $\mathcal{T}$ by Frank--Wolfe steps: each step moves $t$ toward the vertex of $\mathcal{T}$ that
minimizes a linear function of $t$ built from the selection objective, given below. We now identify that
vertex. To this end, write $a_j := \theta_{G_j}^{\top}W_j\,\theta_{G_j}\ge0$,
$j\in\mathcal{I}$, for the Fisher-weighted squared norm of group~$j$ at $\theta$. At a stationary point $\theta$ of $\mathcal{L}$, $a_j$ provides the
second-order estimate of the loss increase from removing structure $j$ alone: for $\Delta\theta$ with
$(\Delta\theta)_{G_j}=-\theta_{G_j}$ and zeros elsewhere, we have
\[
  \mathcal{L}(\theta+\Delta\theta)-\mathcal{L}(\theta)\;\approx\;
  \tfrac12\,\theta_{G_j}^{\top} H_j\,\theta_{G_j}\;\approx\;\tfrac12\,a_j,
\]
with the Fisher block $W_j$ replacing the Hessian block $H_j$ (Section~\ref{sec:method}). 
Let $g(t)$ be the gradient of the selection objective $\mathcal{J}_\delta(t;\theta)$ with respect to $t$
with the weights frozen at the minimizer $\theta=\theta^\star(t)$; coordinatewise,
\begin{equation}
  \label{eq:theory-upper-grad}
  g_j(t)
  \;=\;
  \frac{\partial \mathcal{J}_\delta}{\partial t_j}(t;\theta)\Big|_{\theta=\theta^\star(t)}
  \;=\;
  -\,\frac{\delta}{t_j}\, a_j , \qquad j\in\mathcal{I}.
\end{equation}
The dependence of $\theta^\star(t)$ on $t$ is not differentiated; this is the standard first-order
treatment of the upper level. On the polytope $\mathcal{T}$, every linear function attains its minimum at a
vertex. Since the vertices of $\mathcal{T}$ are the feasible masks, the linear function
$u \mapsto\langle g(t), u\rangle$ is minimized over $\mathcal{T}$ at a feasible mask.
By~\eqref{eq:theory-upper-grad}, that vertex is a solution of
\begin{equation}
  \label{eq:theory-exact-fw-oracle}
  \max_{s\in\mathcal{S}}
  \sum_{j\in\mathcal{I}}
  \frac{\delta}{t_j}\, a_j\,s_j .
\end{equation}
Solving~\eqref{eq:theory-exact-fw-oracle} exactly is hard, because $F(s)$ in $\mathcal{S}$ is not additive in
$s$: the FLOPs of a layer depend on the widths of its neighbors. The following result gives an approximate
solution when the FLOP constraint is replaced by an additive one, $\sum_j c_j s_j\le B$ with fixed costs
$c_j>0$ for each structure $j$ and $B=p\,F_{\mathrm{tot}}$, and the binary constraint is relaxed.

\begin{proposition}[Global threshold]
\label{prop:theory-fw-direction}
Let $t\in(0,1]^N$ with $\theta=\theta^\star(t)$ held fixed, and let $u$ be a vertex solution of
\begin{equation}
  \label{eq:theory-relaxed-lp}
  \max_{u\in[0,1]^N}\ \sum_{j\in\mathcal{I}} \frac{\delta}{t_j}\, a_j\,u_j
  \qquad\text{subject to}\qquad
  \sum_{j\in\mathcal{I}} c_j\,u_j \le B .
\end{equation}
Then there is $\lambda\ge0$ such that $u_j=1$ if $a_j/(t_j c_j)>\lambda$ and $u_j=0$ if
$a_j/(t_j c_j)<\lambda$, and at most one coordinate of $u$ is fractional.
\end{proposition}

Proposition~\ref{prop:theory-fw-direction} says that the retained structures are those with
$a_j/(t_j c_j)>\lambda$: a single cutoff $\lambda$, common to all layers, on the second-order loss estimate
per unit FLOP, weighted by $1/t_j$. An optimal vertex of~\eqref{eq:theory-relaxed-lp} is obtained by adding
structures in decreasing order of $a_j/(t_j c_j)$ until the budget is exhausted. The weight $1/t_j$ means that a structure with a smaller
score $t_j$ is retained at a smaller value of $a_j/c_j$: a group whose weights have resisted the pull
of a low score is a candidate to return, so the search is self-correcting rather than one-way.

%% file: algorithm.tex
\section{Algorithm}
\label{sec:algorithm}

Section~\ref{sec:theory} suggests the following idealized procedure for solving the bilevel
program~\eqref{eq:bilevel}.

\paragraph{Idealized procedure.}
Fix an increasing sequence $\delta_1<\delta_2<\cdots$ with $\delta_k\to\infty$, a tolerance sequence
$\eta_k\to0$, and a step size $\alpha\in(0,1)$. Start from a feasible $t\in\mathcal{T}^{\circ}$. For
$k=1,2,\ldots$, repeat the following Frank--Wolfe step on $\mathcal{P}_{\delta_k}$ until $t$ is an
$\eta_k$-minimizer of $\mathcal{P}_{\delta_k}$:
\begin{itemize}
  \item[(a)] compute a lower-level minimizer $\theta^\star(t)\in\arg\min_\theta\mathcal{F}_{\delta_k}(\theta;t)$;
  \item[(b)] compute the vertex $s\in\mathcal{S}$ solving~\eqref{eq:theory-exact-fw-oracle} at $\theta^\star(t)$;
  \item[(c)] move the scores, $t\leftarrow(1-\alpha)\,t+\alpha\,s$.
\end{itemize}
The scores $t$ stay in $\mathcal{T}^{\circ}$, since $\mathcal{T}$ is convex and $\alpha<1$. If the loop at each $\delta_k$
reaches an $\eta_k$-minimizer, then by Theorem~\ref{thm:theory-corner-concentration} every accumulation
point of the weights $\theta^\star(t)$ along this procedure is optimal for the binary
problem~\eqref{eq:pruning-obj}, and every group whose score stays below one is zeroed.

\paragraph{Practical modifications.}
Four ingredients of the idealized procedure cannot be carried out as stated; we list each with what
replaces it.
\begin{description}
  \item[\normalfont\emph{Modification 1 (lower-level training).}] A global minimizer of $\mathcal{F}_\delta(\cdot\,;t)$ in step (a) is out of
  reach: the loss is nonconvex and every step would require a full training run. We run $m_r$ epochs of a
  first-order optimizer on $\mathcal{F}_\delta(\theta;t)$ instead, continuing from the weights of the previous
  iteration, with $m_r$ growing with $r$; at iteration $R$ the scores have reached a vertex $s$ and
  the lower-level problem $\mathcal{F}_\delta(\theta;s)$ is the restricted problem~\eqref{eqn:inner-min} at $s$.
  \item[\normalfont\emph{Modification 2 (oracle).}] The gradient~\eqref{eq:theory-upper-grad} in step (b) involves the expectation
  $\mathbb{E}_{(x,y)}[(\partial\mathcal{L}/\partial\theta_i)^2]$ in $W$; once per iteration we replace it by the
  average of the squared per-example gradients over a fixed sample of training examples.
  Problem~\eqref{eq:theory-exact-fw-oracle} is then intractable, and we use the solution
  of~\eqref{eq:theory-relaxed-lp} given by Proposition~\ref{prop:theory-fw-direction}: structures are visited in
  decreasing order of $a_j/(t_j c_j)$, where $c_j$ is the increase in $F(s)$ from adding structure $j$ to the
  mask with the per-layer minima filled first, each added if $F(s)\le p\,F_{\mathrm{tot}}$ still holds and skipped otherwise. The uniform start
  $p\mathbf 1$ need not lie in $\mathcal{T}$ (it differs from a feasible point by less than $1/N_\ell$ per
  coordinate), so every vertex, including the final one, is checked against the exact FLOP count of the deployed
  network, and the reported budget is met exactly (Appendix~\ref{sec:corner-construction}).
  \item[\normalfont\emph{Modification 3 (per-layer minima).}] The truncated training of Modification 1 leaves the weights noisy in
  early iterations, and a vertex built from them can retain only a handful of structures in a narrow layer, after
  which the lost capacity cannot be regained. The vertex is therefore required to retain at least
  $k^{[\ell]}_{\min}(r)=\max\big(k_{\mathrm{safe}},\ \mathrm{round}(\rho_r\,p\,N_\ell)\big)$ structures in each
  layer $\ell$, where $\mathcal{I}_\ell=\{j:\ell(j)=\ell\}$, $N_\ell=|\mathcal{I}_\ell|$, $\rho_r$ decreases
  geometrically from $1$ and $k_{\mathrm{safe}}$ is a small constant (\Cref{tab:hparams-structured}): a
  proportional floor early, relaxed as the scores stabilize. Once $\rho_r$ has decayed to the constant floor, the
  constrained set is a fixed finite family of masks, and the results of Section~\ref{sec:theory} apply to it
  unchanged.
  \item[\normalfont\emph{Modification 4 (schedule).}] The limit $\delta_k\to\infty$ with a loop at each $\delta_k$ is
  replaced by $R$ iterations with $\delta_r=\gamma^{\,r-1}\delta_1$ and one pass through (a)--(c) per iteration.
  The step size becomes iteration-dependent, $\alpha_r$, and reaches $1$ at $r=R-1$, so that the last iteration
  trains the vertex $s$ from (b).
\end{description}

\paragraph{Implementation.}
\Cref{alg:gfw} states the resulting procedure; its output is the pruned model. All schedules and values
are listed in \Cref{tab:hparams-structured} in the appendix.

\begin{algorithm}[H]
  \caption{\method{}: structured pruning to a FLOP budget~$p$.}
  \label{alg:gfw}
  \begin{algorithmic}[1]
    \Require Dense model $\theta^{(0)}$, FLOP fraction $p$, iterations $R$,
             schedules $m_r$, $\alpha_r$, $k^{[\ell]}_{\min}(r)$, coupling growth $\gamma>1$, initial coupling $\delta_1$
    \State $\theta\leftarrow\theta^{(0)}$,\; $t_j\leftarrow p$ for all $j$,\; $s\leftarrow\mathbf 0$,\;
           $\delta\leftarrow\delta_1$
    \For{$r=1,2,\dots,R$}
      \If{$r>1$}
        \State Estimate $W$ and $a_j$ at the current $\theta$
        \State Build $s$ as in Appendix~\ref{sec:corner-construction}
        \State $t\leftarrow(1-\alpha_{r-1})\,t+\alpha_{r-1}\,s$,\quad $\delta\leftarrow\gamma\,\delta$
      \EndIf
      \State Run $m_r$ epochs of the optimizer on $\mathcal{F}_\delta(\theta;t)$
    \EndFor
    \State \Return subnetwork selected by $s$ with weights $\theta$
  \end{algorithmic}
\end{algorithm}

%% file: experiments.tex
\section{Experiments}
\label{sec:experiments}

We evaluate \method{} under a FLOP budget on ResNet-56/CIFAR-10/100 and ResNet-50/CIFAR-100
(\Cref{sec:structured-results}; full tables in \Cref{sec:app-full-tables}), on ResNet-50/ImageNet
(\Cref{sec:imagenet-results}) and on two vision transformers on CIFAR-100 (\Cref{sec:vit-results}).
The competitors are DepGraph's group-sparsity pruner GroupSL~\citep{Fang2023depgraph}, Group
Taylor~\citep{molchanov2019importance,Fang2023depgraph}, Structured LAMP~\citep{LAMP2021}, a
FLOP-targeted adaptation of HALP (HALP/FLOP-T;~\citealp{shen2022halp}), Isomorphic pruning~\citep{fang2024isomorphic}, a
coupled OSSCAR-style reconstruction (Coupled OSSCAR;~\citealp{meng2024osscar}) and group-magnitude
pruning~\citep{li2017pruning}; not every method is run on every benchmark.  Each is our own run from
the same dense model to the same FLOP target, measured with the same operation counter
(\Cref{sec:competitor-protocol}); on CIFAR-10 we also compare with the published results collected
by \citet[Table~1]{Fang2023depgraph}.  \method{} never uses more epochs in total than the
longest-trained competitor.  To isolate the value of the global budget, we also run \method{} with a
uniform per-layer allocation, as used by \citet{zimmer2025compression};
see \Cref{sec:app-alloc-ablation}.

\subsection{ResNets on CIFAR}
\label{sec:structured-results}
\paragraph{Setup.} All convolutional filters and hidden fully connected neurons can be pruned; the
final classifier cannot.  ResNet-56/CIFAR-10 starts from DepGraph's released checkpoint
($93.53\%$ top-1); for ResNet-56/CIFAR-100 no public checkpoint exists, so we train our own
($72.53\%$, \Cref{sec:hyperparams-comparison}); ResNet-50/CIFAR-100 starts from a public checkpoint.
\method{} runs \Cref{alg:gfw} with $R=20$ iterations and $200$ epochs in total: $3$ in each of the
first $16$ iterations, then $4$, $13$ and $35$, and $100$ in the final iteration on the selected
mask (other values in \Cref{tab:hparams-structured}).  Each competitor trains the pruned network
for $100$ epochs, under cross-entropy or with distillation, so the comparison matches the training
of the pruned network (\Cref{tab:competitor-epochs}).  Results are last-epoch top-1 accuracy, 3-seed
mean $\pm$ standard deviation.

\begin{figure*}[t]
  \centering
  \includegraphics[width=0.85\textwidth]{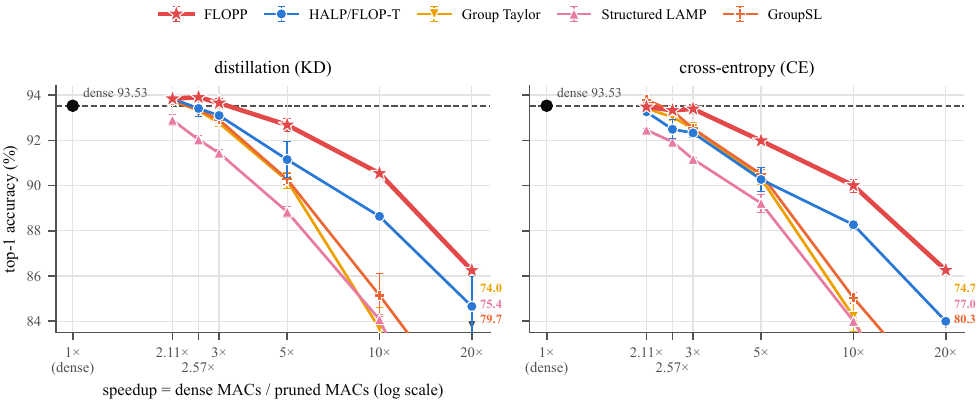}
  \caption{ResNet-56 / CIFAR-10: top-1 accuracy against speedup (dense over pruned MACs, log
    scale) under distillation (left) and cross-entropy (right), from DepGraph's released checkpoint
    ($93.53\%$, dashed).  3-seed mean $\pm$ one standard deviation; points below the axis are marked
    by an arrow.  Values in \Cref{tab:resnet56-cifar10-main-competitors}.}
  \label{fig:resnet56-cifar10}
\end{figure*}
On CIFAR-10 (\Cref{fig:resnet56-cifar10}), under distillation \method{} is the best entry, or
within one combined standard deviation of it, at every budget, and from $5\times$ it leads the
strongest competitor, HALP/FLOP-T, by $1.5$ to $1.9$ points.  Under cross-entropy GroupSL is ahead
at $2.11\times$ and level at $2.57\times$; from $3\times$ \method{} leads by $0.9$ to $2.3$ points.
With a single selection step instead of $19$, \method{} reduces to one-shot Fisher pruning, level
with Group Taylor at $5\times$ and about $10$ points ahead at $20\times$; the annealed loop adds
$3.5$ and $2.4$ points more (\Cref{sec:magnitude-comparison}).  This justifies selecting structures
gradually rather than once, as both HALP/FLOP-T and \method{} do.

Against the published results, which exist only at mild compression
(\Cref{fig:resnet56-cifar10-published} in \Cref{sec:app-full-tables}), \method{} under distillation is
the strongest entry; without distillation, as in the published methods, it falls below DepGraph.

\begin{figure*}[t]
  \centering
  \includegraphics[width=0.85\textwidth]{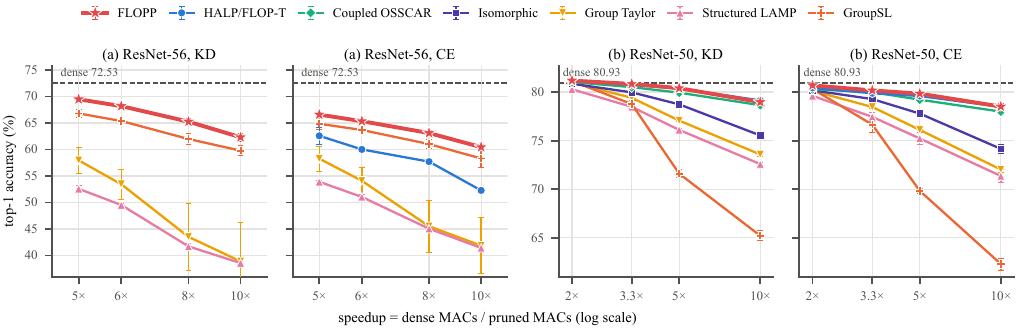}
  \begin{subfigure}{0pt}\phantomsubcaption\label{fig:resnet56-cifar100}\end{subfigure}%
  \begin{subfigure}{0pt}\phantomsubcaption\label{fig:resnet50-cifar100}\end{subfigure}
  \caption{CIFAR-100: top-1 accuracy against speedup under distillation (KD) and cross-entropy (CE)
    for (a) ResNet-56, from a self-trained dense model ($72.53\%$), and (b) ResNet-50, from a public
    checkpoint ($80.93\%$, $23.7$M parameters); dense model dashed.  HALP/FLOP-T was run under
    cross-entropy only on ResNet-56.  3-seed mean $\pm$ one standard deviation.  Values in
    \Cref{tab:resnet56-cifar100,tab:resnet50-cifar100}.}
  \label{fig:cifar100}
\end{figure*}

On ResNet-56/CIFAR-100 (\Cref{fig:resnet56-cifar100}) \method{} is the best entry at every budget
under both objectives, with no competitor within one combined standard deviation; it leads GroupSL
by $2.5$ to $3.3$ points under distillation and $1.7$ to $2.1$ under cross-entropy.  Distillation
helps \method{} and GroupSL but not Group Taylor or Structured LAMP: its benefit depends on the
mask it is given.  A uniform per-layer allocation costs \method{} $2.6$ points at $5\times$ and
$4.4$ at $10\times$ (\Cref{sec:app-alloc-ablation}).

\paragraph{ResNet-50/CIFAR-100.} At $50\%$, $30\%$, $20\%$ and $10\%$ retained FLOPs
(details in \Cref{sec:app-full-tables}), the outcome is a tie
(\Cref{fig:resnet50-cifar100}): \method{} has the highest mean at $50\%$, $30\%$ and $20\%$, but
HALP/FLOP-T is within one combined standard deviation in most cases and level at $10\%$.  The field
separates in the tail: from $50\%$ to $10\%$, \method{}, HALP/FLOP-T and Coupled OSSCAR lose about
$2$ points, Isomorphic, Group Taylor and Structured LAMP $5$ to $8$, and GroupSL ends $13.8$ (KD)
and $16.2$ (CE) points behind \method{}.

\begin{table}[t]
\centering \footnotesize
\caption{ResNet-50 / ImageNet-1k at $1.99$\,G ($2.07\times$), from the torchvision \textsc{V2}
  checkpoint ($80.854\%$).  Single seed; best entry and any within $0.1$ of it in bold.}
\label{tab:resnet50-imagenet}
\setlength{\tabcolsep}{6pt}
\begin{tabular}{l|cc}
\toprule
method & CE & KD \\
\midrule
\method{}       & $\mathbf{76.49}$ & $77.04$ \\
HALP/FLOP-T     & $76.13$  & $\mathbf{77.70}$  \\
Group Taylor    & $\mathbf{76.50}$  & $76.68$  \\
GroupSL         & $74.29$  & $73.73$  \\
Structured LAMP & $72.67$  & $69.06$  \\
\bottomrule
\end{tabular}
\end{table}

\begin{table}[t]
\centering \footnotesize
\caption{Vision transformers on CIFAR-100: DeiT-Tiny at $33.3\%$ of the dense MACs ($3\times$) and
  ViT-B/16 at $26.3\%$ ($3.8\times$).  All methods start from the same fine-tuned checkpoint and
  train for $100$ epochs, with $0.3\,$CE$\,+\,0.7\,$KD on DeiT-Tiny and cross-entropy with label
  smoothing on ViT-B/16.  Last-epoch top-1, single seed; best entry and any within $0.1$ of it in
  bold.  MACs (G) of the compact model.}
\label{tab:deit-cifar100}\label{tab:vit-cifar100}
\setlength{\tabcolsep}{4pt}
\begin{tabular}{l|cc|cc}
\toprule
 & \multicolumn{2}{c|}{DeiT-Tiny} & \multicolumn{2}{c}{ViT-B/16} \\
method & top-1 & MACs & top-1 & MACs \\
\midrule
Dense             & $78.74$ & $1.254$ & $92.08$ & $17.56$ \\
\midrule
Isomorphic        & $71.45$ & $0.412$ & $85.10$ & $4.52$ \\
Group Taylor      & $64.20$ & $0.411$ & $\mathbf{85.99}$ & $4.59$ \\
GroupSL           & $54.25$ & $0.415$ & $85.05$ & $4.54$ \\
Structured LAMP   & $62.67$ & $0.415$ & $75.00$ & $4.32$ \\
Magnitude         & $57.97$ & $0.416$ & $73.12$ & $4.50$ \\
\midrule
\method{}         & $\mathbf{75.22}$ & $0.418$ & $\mathbf{85.98}$ & $4.61$ \\
\bottomrule
\end{tabular}
\end{table}

\subsection{Scaling to ImageNet: ResNet-50}
\label{sec:imagenet-results}
Every method starts from the torchvision \textsc{IMAGENET1K\_V2} checkpoint ($80.854\%$, $4.12$\,G
operations) and prunes to DepGraph's $1.99$\,G anchor ($2.07\times$;~\citealp{Fang2023depgraph}).
\method{} runs $R=20$ iterations over $120$ epochs, all of which train the weights; the last $60$
train the compact network on the selected mask, which meets the budget exactly
(\Cref{sec:corner-construction}).  Each competitor trains the pruned network for $90$ epochs, under
cross-entropy or with \method{}'s distillation loss (\Cref{tab:hparams-imagenet}).  Under
cross-entropy \method{} and Group Taylor are tied for best (\Cref{tab:resnet50-imagenet}); under
distillation \method{} is second, $0.66$ behind HALP/FLOP-T.  At the same operation count the
pruned networks range from $10.7$M parameters (Group Taylor) to $17.9$M (HALP/FLOP-T), with
\method{} at $12.2$ to $12.7$M, so a FLOP budget does not fix the parameter count.

\subsection{Vision Transformers on CIFAR-100}
\label{sec:vit-results}
We prune DeiT-Tiny~\citep{touvron2021deit} and ViT-B/16~\citep{dosovitskiy2020image}, each
fine-tuned on CIFAR-100 ($78.74\%$ and $92.08\%$), with the embedding width fixed.  The prunable
structures are MLP neurons, attention heads and the dimensions within each head; on ViT-B/16
\method{} prunes whole heads only.  The budget is the analytic count of matrix MACs.  Every method
starts from the same checkpoint and trains for $100$ epochs in total with the same loss
(\Cref{tab:hparams-vit}); HALP/FLOP-T is not used, since HALP is designed for convolutional networks
only~\citep{shen2022halp}.  On DeiT-Tiny (\Cref{tab:deit-cifar100}) \method{} reaches $75.22\%$,
$3.8$ points above Isomorphic pruning and $11$ or more above the rest.  On ViT-B/16
\method{} and Group Taylor are tied for best ($85.98\%$ and $85.99\%$),
although \method{} searches a smaller space, pruning whole heads only.

%% file: limitations_conclusion.tex
\section{Conclusion and Limitations}
\label{sec:conclusion}
We presented \method{}, a structured pruning method built on a bilevel continuous relaxation
over the budget polytope.  A single global FLOP budget is allocated across layers by Frank--Wolfe
steps that rank structures by their estimated loss per FLOP, and the coupling anneals the
relaxation to a binary mask that meets the budget exactly.  Under matched protocols, \method{}
is competitive with or ahead of the strongest competitor on every benchmark.

Limitations of our work include single-seed ImageNet and transformer results, and an evaluation
of the transformers on CIFAR-100 only.  These are limitations of the present empirical
study rather than of the formulation itself, which is architecture-agnostic and depends only on the
choice of mask groups and global budget.  Scaling the experiments to larger architectures requires
substantially more computation, and we leave a comprehensive evaluation on large language models
to future work.  Two limitations concern the method itself. First, the budget counts FLOPs, so networks that
meet it can still differ in parameter count and measured speed. Second, until its final iteration
\method{} trains the full network, so a selection epoch costs as much as a dense epoch, more than
an epoch on the pruned network.  By reducing inference cost, \method{} can lower energy use and
enable deployment on smaller hardware, though compressed models should be evaluated for
reliability before deployment in consequential settings.

%% file: appendix.tex
\appendix
\section{Proofs}
\label{sec:appendix-theory}

We use the notation of Section~\ref{sec:theory}, with the coupling $-\log t$ of~\eqref{eq:obj-theta}. We write
\[
  q_j(\theta) \;:=\; \|\theta_{G_j}\|_2^2 \;\ge\; 0
\]
for the energy of group $j$ that appears in $\mathcal{F}_\delta$. Trivially $q_j(\theta)=0$ if and only if $\theta_{G_j}=\mathbf 0$, and $q_j(\theta^{(k)})\to0$ implies $\theta^{(k)}_{G_j}\to\mathbf 0$. {The fixed (stop-gradient) group Fisher block $W_j$ of Section~\ref{sec:method} does \emph{not} appear in $\mathcal{F}_\delta$; it enters the upper-level objective $\mathcal{J}_\delta$ through the Fisher saliency $a_j(\theta):=\theta_{G_j}^{\top}W_j\theta_{G_j}$, and hence the reduced objective $\mathcal{P}_\delta(t)=\mathcal{J}_\delta(t;\theta^\star(t))$ of Section~\ref{sec:theory}. We write $\mathcal{H}_\delta(t):=\min_\theta\mathcal{F}_\delta(\theta;t)=\mathcal{F}_\delta(\theta^\star(t);t)$ for the value of the lower level. By the definition of $W$ (Section~\ref{sec:method}), $W_j\succeq\epsilon I$, and $W_j\preceq C\,I$ with $C:=\max_j\lambda_{\max}(W_j)<\infty$; hence
\begin{equation}
\label{eq:metric-bounds}
  \epsilon\,q_j(\theta)\;\le\;a_j(\theta)\;\le\;C\,q_j(\theta)\qquad\text{for every }\theta\text{ and }j.
\end{equation}
{Throughout the analysis $W_1,\ldots,W_N$ are fixed symmetric matrices, as in the stop-gradient
definition of Section~\ref{sec:method}; their definition presupposes that $\mathcal{L}$ is differentiable,
which we assume alongside (A1). All statements hold for any fixed selection $t\mapsto\theta^\star(t)$ of a
lower-level minimizer.}}

\begin{assumption}[Regularity]
\label{asm:appendix-regularity}
The following hold throughout.
\begin{enumerate}
  \item[(A1)] \emph{Continuity.} $\mathcal{L}:\mathbb{R}^d\to\mathbb{R}$ is continuous.
  \item[(A2)] \emph{Coercivity.} $\mathcal{L}$ is coercive on every linear subspace of
    $\mathbb{R}^d$ of the form $\{\theta:\theta_S=\mathbf{0}\}$
    with $S\subseteq[d]$; in particular, with (A1), $\mathcal{L}^{\star}(s)$ is
    attained for every $s\in\mathcal{S}$.
\end{enumerate}
\end{assumption}

The coercivity condition (A2) holds in our runs, where $\mathcal{L}$ includes weight decay.
The proofs also use the following consequence of the coverage assumption of
Section~\ref{sec:budget-polytope}, that every structure is retained by at least one feasible mask.

\begin{lemma}[Approachability]
\label{lem:appendix-coverage}
Every feasible mask $s\in\mathcal{S}$ is the limit of a sequence in
$\mathcal{T}^{\circ}=\mathcal{T}\cap(0,1]^N$.
\end{lemma}

\begin{proof}
For each $j\in\mathcal{I}$, let $s^{(j)}\in\mathcal{S}$ be a feasible mask with $s^{(j)}_j=1$, which exists
by the coverage assumption, and define
\[
  s'=\frac{1}{N}\sum_{j\in\mathcal{I}}s^{(j)}\in\mathcal{T}.
\]
Every coordinate of $s'$ is strictly positive.  Given any $s\in\mathcal{S}$, set
$t^{(k)}=(1-1/k)s+(1/k)s'$ for $k\ge2$.  Then $t^{(k)}\in\mathcal{T}^{\circ}$ and $t^{(k)}\to s$.
\end{proof}

{The coverage assumption holds automatically for channel-type structures, where all structures of a
layer have the same cost: given any feasible mask, replacing one retained structure of layer $\ell(j)$ by
$j$ changes neither $F(s)$ nor the per-layer counts, so every structure belongs to some feasible mask as
soon as $\mathcal{S}$ is nonempty.}

{The next two results are the identity-metric ($W_j=I$) versions of
Theorem~\ref{thm:theory-coupling-limit} and Theorem~\ref{thm:theory-corner-concentration}, stated for the
coupled objective $\mathcal{F}_\delta$ minimized jointly over $(\theta,t)$; the general case is reduced to
them below. Write
\[
  v^\star_{I}(\delta)\;:=\;\inf_{\theta\in\mathbb{R}^d,\;t\in\mathcal{T}^{\circ}}\mathcal{F}_{\delta}(\theta;t)
  \;=\;\inf_{t\in\mathcal{T}^{\circ}}\mathcal{H}_\delta(t).
\]}

\begin{lemma}[Limit of the coupled relaxation, identity metric]
\label{lem:appendix-magnitude-limit}
{Under (A1)--(A2), $v^\star_{I}(\delta)$ is nondecreasing in $\delta$,
$v^\star_{I}(\delta)\le v^\star_{\mathrm{bin}}$ for every finite $\delta$, and
$\lim_{\delta\to\infty}v^\star_{I}(\delta)=v^\star_{\mathrm{bin}}$.}
\end{lemma}

\begin{proof}
We prove monotonicity, the finite-coupling upper bound, and the asymptotic lower
bound.

\emph{Monotonicity.}
For $0<\delta_1\le\delta_2$ and any $(\theta,t)$,
\[
  \mathcal{F}_{\delta_2}(\theta;t)-\mathcal{F}_{\delta_1}(\theta;t)
  =
  (\delta_2  - \delta_1)\sum_{j=1}^{N}(-\log t_j)\,q_j(\theta)
  \ge0,
\]
because $-\log t\ge0$ for every $t\in(0,1]$.
Taking the infimum over $(\theta,t)\in\mathbb{R}^d\times\mathcal{T}^{\circ}$
shows that $v^\star_{I}(\delta)$ is nondecreasing.

\emph{Upper bound.}
Fix $s\in\mathcal{S}$ and choose
$\theta^{(s)}$ attaining $\mathcal{L}^{\star}(s)$, so that
$\theta_{G_j}^{(s)}=0$ whenever $s_j=0$.  By Lemma~\ref{lem:appendix-coverage}, take
$t^{(k)}\in\mathcal{T}^{\circ}$,  with $t^{(k)}\to s$.  Then
\begin{align}
\label{eqn:F_s_k}
  \mathcal{F}_{\delta}(\theta^{(s)};t^{(k)})
  =
  \mathcal{L}(\theta^{(s)})
  +
  \delta\sum_{j:s_j=1}(-\log t^{(k)}_j)\,q_j(\theta^{(s)}),
\end{align}
where the summation has only terms with $s_j = 1$ 
because all other terms with $s_j=0$ vanish.  Since $t^{(k)}_j\to1$ for $s_j=1$ and $(-\log 1)=0$, the coupling term tends to zero.  Hence
$v^\star_{I}(\delta)\le\mathcal{L}^{\star}(s)$ for all $s$, and minimizing over
$s\in\mathcal{S}$ gives
$v^\star_{I}(\delta)\le v^\star_{\mathrm{bin}}$.

\emph{Lower bound.}
Assume for contradiction that
$\liminf_{\delta\to\infty}v^\star_{I}(\delta) < v^\star_{\mathrm{bin}}$.  Then for
some $h > 0$ there are $\delta_k\to\infty$ and
$(\theta^{(k)},t^{(k)})\in\mathbb{R}^d\times\mathcal{T}^{\circ}$ such that
\[
  \mathcal{F}_{\delta_k}(\theta^{(k)};t^{(k)})
  \le v^\star_{\mathrm{bin}}-2h.
\]

{\bf Step 1:} Since the coupling term (second term on the right of \eqref{eqn:F_s_k}) is nonnegative, we have
$\mathcal{L}(\theta^{(k)})\le v^\star_{\mathrm{bin}}-2h$.
By (A2), $\{\theta^{(k)}\}$ is bounded. Also, 
$\{t^{(k)}\}$ is bounded because $\mathcal{T}\subset[0,1]^N$ is compact. Thus, there exists a subsequence of $\{(\theta^{(k)}, t^{(k)})\}$ converging to a point $(\bar{\theta}, \bar{t})$. To avoid relabeling, we denote that subsequence with $\{(\theta^{(k)}, t^{(k)})\}$.

{\bf Step 2:} For any coordinate $j$ with $\bar{t}_j<1$, the factor
${\delta_k} (-\log t^{(k)}_j)$ diverges to $+\infty$ as $k \to +\infty$: if
$\bar{t}_j\in(0,1)$ this follows from $-\log\bar{t}_j>0$, and if
$\bar{t}_j=0$ it follows from $(-\log t)\to\infty$ as $t\to0^+$.  The products
$\delta_k (-\log t^{(k)}_j)\,q_j(\theta^{(k)})$ remain bounded because
their sum is bounded by
$\mathcal{F}_{\delta_k}(\theta^{(k)};t^{(k)})-\mathcal{L}(\theta^{(k)})$ on
the convergent subsequence.  Since $\delta_k(-\log t^{(k)}_j)\to+\infty$, this forces
$q_j(\theta^{(k)})\to0$, and since $q_j(\theta)=\|\theta_{G_j}\|_2^2$ it follows that
$\theta^{(k)}_{G_j}\to\mathbf 0$.  Therefore
$\bar{\theta}_{G_j}=\mathbf{0}$ for every $j$ with $\bar{t}_j<1$.

{\bf Step 3:} Write $\bar{t}$ as a convex combination of feasible vertices,
$\bar{t}=\sum_\ell \, \alpha_\ell s^{(\ell)}$, with
$s^{(\ell)}\in\mathcal{S}$ and $\alpha_\ell>0$ such that $\sum_\ell \alpha_\ell = 1$.  If $\bar{t}_j=1$, then
every active vertex in this convex combination has $s^{(\ell)}_j=1$.
Choose any active vertex $s^{(\ell)}$.  Whenever $s^{(\ell)}_j = 0$, we have
$\bar{t}_j<1$, hence $\bar{\theta}_{G_j}=\mathbf{0}$ by the above argument. Thus, $\bar{\theta}$ is feasible
for the binary problem at $s^{(\ell)}$, and
\[
  \mathcal{L}(\bar{\theta})\ge
  \mathcal{L}^{\star}(s^{(\ell)})\ge v^\star_{\mathrm{bin}}.
\]

Finally, to establish the contradiction, $\mathcal{L}(\theta^{(k)})\to\mathcal{L}(\bar{\theta})$ by (A1), while
$\mathcal{L}(\theta^{(k)})\le v^\star_{\mathrm{bin}}-2h$ for large $k$. Thus $\mathcal{L}(\bar{\theta})\le v^\star_{\mathrm{bin}}-2h$,
which contradicts $\mathcal{L}(\bar{\theta})\ge v^\star_{\mathrm{bin}}$ established above.
Therefore, $\liminf_{\delta\to\infty}v^\star_{I}(\delta)\ge v^\star_{\mathrm{bin}}$.
Together with the upper bound, this proves the limit.
\end{proof}

\begin{lemma}[Vanishing on low-score groups, identity metric]
\label{lem:appendix-magnitude-concentration}
{Let $\delta_k\to\infty$ and let $(\theta^{(k)},t^{(k)})\in\mathbb{R}^d\times\mathcal{T}^{\circ}$ satisfy
$\mathcal{F}_{\delta_k}(\theta^{(k)};t^{(k)})\le v^\star_{I}(\delta_k)+\eta_k$ with $\eta_k\to0$. Then, under
(A1)--(A2), every accumulation point $(\theta^\star,t^\star)$ satisfies the two conclusions of
Theorem~\ref{thm:theory-corner-concentration}.}
\end{lemma}

\begin{proof}
  Let $(\theta^\star, t^\star)$ be an accumulation point of $\{(\theta^{(k)}, t^{(k)})\}$. The sequence is bounded: since the coupling term is nonnegative, $\mathcal{L}(\theta^{(k)}) \leq \mathcal{F}_{\delta_k}(\theta^{(k)}; t^{(k)}) \leq v^\star_{I}(\delta_k) + \eta_k \leq v^\star_{\mathrm{bin}} + \eta_k$, so boundedness follows from (A2). Steps 2 and 3 in the proof of Lemma~\ref{lem:appendix-magnitude-limit} apply with the same coupling bound: for each $j$, $\delta_k\,(-\log t^{(k)}_j)\,q_j(\theta^{(k)}) \leq v^\star_{\mathrm{bin}} + \eta_k - \mathcal{L}(\theta^{(k)})$, which is bounded. For $j$ with $t^\star_j < 1$, $\delta_k\,(-\log t^{(k)}_j) \to \infty$, forcing $q_j(\theta^{(k)})\to0$ and hence $\theta^\star_{G_j} = \mathbf{0}$ since $q_j(\theta)=\|\theta_{G_j}\|_2^2$. This gives the second conclusion of the theorem. Step~3 produces $s \in \mathcal{S}$ with $\theta^\star$ feasible for the binary problem at $s$, so $\mathcal{L}(\theta^\star) \geq \mathcal{L}^\star(s) \geq v^\star_{\mathrm{bin}}$. For the reverse bound, $\mathcal{L}(\theta^\star) \leq \lim_k \mathcal{F}_{\delta_k}(\theta^{(k)}; t^{(k)}) = \lim_k v^\star_{I}(\delta_k) = v^\star_{\mathrm{bin}}$, where the
  first equality uses $v^\star_{I}(\delta_k)\le\mathcal{F}_{\delta_k}(\theta^{(k)};t^{(k)})\le v^\star_{I}(\delta_k)+\eta_k$ with $\eta_k \to 0$ and the second is the Lemma. Hence $\mathcal{L}(\theta^\star) = v^\star_{\mathrm{bin}}$, giving the first. 
  \end{proof}

{

{
\begin{proof}[Proof of Theorem~\ref{thm:theory-coupling-limit}]
Throughout, $\theta^\star(t)$ denotes any minimizer of $\mathcal{F}_\delta(\cdot\,;t)$, which exists
because $\mathcal{F}_\delta(\cdot\,;t)$ is continuous and coercive by (A1)--(A2). Write
$R_\delta(\theta,t):=\delta\sum_j(-\log t_j)\,q_j(\theta)\ge0$ for the identity-metric coupling term, so
that $\mathcal{F}_\delta(\theta;t)=\mathcal{L}(\theta)+R_\delta(\theta,t)$, and note that by~\eqref{eq:metric-bounds}
\begin{equation}
\label{eq:sandwich}
  \begin{aligned}
    \mathcal{L}(\theta)+\epsilon\,R_\delta(\theta,t)\;&\le\;\mathcal{J}_\delta(t;\theta)\\
    &\le\;\mathcal{L}(\theta)+C\,R_\delta(\theta,t)\quad\text{for all }(\theta,t),
  \end{aligned}
\end{equation}
since $\mathcal{J}_\delta(t;\theta)=\mathcal{L}(\theta)+\delta\sum_j(-\log t_j)\,a_j(\theta)$. Also
$\mathcal{L}(\theta)+\epsilon\,R_\delta(\theta,t)=\mathcal{F}_{\epsilon\delta}(\theta;t)$.

\emph{Lower bound.} For any $t\in\mathcal{T}^{\circ}$, the left inequality of~\eqref{eq:sandwich} at
$\theta=\theta^\star(t)$ gives
$\mathcal{P}_\delta(t)\ge\mathcal{F}_{\epsilon\delta}(\theta^\star(t);t)\ge v^\star_{I}(\epsilon\delta)$. Hence
$v^\star(\delta)\ge v^\star_{I}(\epsilon\delta)$, and $v^\star_{I}(\epsilon\delta)\to v^\star_{\mathrm{bin}}$ as
$\delta\to\infty$ by Lemma~\ref{lem:appendix-magnitude-limit}. Thus
$\liminf_{\delta\to\infty}v^\star(\delta)\ge v^\star_{\mathrm{bin}}$.

\emph{Upper bound, for each fixed $\delta$.} Let $s\in\mathcal{S}$ attain $v^\star_{\mathrm{bin}}$ and let
$\theta^{(s)}$ attain $\mathcal{L}^\star(s)$, so $\theta^{(s)}_{G_j}=\mathbf 0$ whenever $s_j=0$. By Lemma~\ref{lem:appendix-coverage}
take $t^{(k)}\in\mathcal{T}^{\circ}$ with $t^{(k)}\to s$, and put $\theta^{(k)}:=\theta^\star(t^{(k)})$ and
$R_k:=R_\delta(\theta^{(k)},t^{(k)})$.

\emph{Step 1.} Since $\theta^{(k)}$ minimizes $\mathcal{F}_\delta(\cdot\,;t^{(k)})$,
\[
  \begin{aligned}
    \mathcal{L}(\theta^{(k)})+R_k&=\mathcal{H}_\delta(t^{(k)})\le\mathcal{F}_\delta(\theta^{(s)};t^{(k)})\\
    &=v^\star_{\mathrm{bin}}+\delta\sum_{j:s_j=1}(-\log t^{(k)}_j)\,q_j(\theta^{(s)})\\
    &\xrightarrow[k\to\infty]{}\;v^\star_{\mathrm{bin}},
  \end{aligned}
\]
because $t^{(k)}_j\to1$ and $(-\log 1)=0$ for $s_j=1$, while $q_j(\theta^{(s)})=0$ for $s_j=0$. Hence
$\limsup_k\big(\mathcal{L}(\theta^{(k)})+R_k\big)\le v^\star_{\mathrm{bin}}$, and in particular
$\limsup_k\mathcal{L}(\theta^{(k)})\le v^\star_{\mathrm{bin}}$ since $R_k\ge0$.

\emph{Step 2: $R_k\to0$.} Suppose not. Then along a subsequence $R_k\ge2h$ for some $h>0$, so by Step~1
$\mathcal{L}(\theta^{(k)})\le v^\star_{\mathrm{bin}}-h$ for all large $k$ in the subsequence. By (A2) the
$\theta^{(k)}$ are bounded; pass to a further subsequence with $\theta^{(k)}\to\bar\theta$. For every $j$
with $s_j=0$ we have $t^{(k)}_j\to0$, so $\delta(-\log t^{(k)}_j)\to\infty$, while
$\delta(-\log t^{(k)}_j)\,q_j(\theta^{(k)})\le R_k\le v^\star_{\mathrm{bin}}+1-\inf\mathcal{L}$ for large
$k$ (Step~1; $\inf\mathcal{L}>-\infty$ by (A1)--(A2)). Hence $q_j(\theta^{(k)})\to0$ and
$\bar\theta_{G_j}=\mathbf 0$ for every $j$ with $s_j=0$, i.e.\ $\bar\theta$ is feasible
for~\eqref{eqn:inner-min} at $s$, so $\mathcal{L}(\bar\theta)\ge\mathcal{L}^\star(s)=v^\star_{\mathrm{bin}}$.
But $\mathcal{L}(\bar\theta)=\lim_k\mathcal{L}(\theta^{(k)})\le v^\star_{\mathrm{bin}}-h$ by (A1), a
contradiction.

\emph{Step 3.} By the right inequality of~\eqref{eq:sandwich},
$\mathcal{P}_\delta(t^{(k)})\le\mathcal{L}(\theta^{(k)})+C\,R_k$, so by Steps 1 and 2
$\limsup_k\mathcal{P}_\delta(t^{(k)})\le v^\star_{\mathrm{bin}}$. Since $t^{(k)}\in\mathcal{T}^{\circ}$,
$v^\star(\delta)\le v^\star_{\mathrm{bin}}$. Together with the lower bound this proves the limit.
\end{proof}

\begin{proof}[Proof of Theorem~\ref{thm:theory-corner-concentration}]
By the left inequality of~\eqref{eq:sandwich} at $\theta^{(k)}=\theta^\star(t^{(k)})$, the hypothesis
$\mathcal{P}_{\delta_k}(t^{(k)})\le v^\star(\delta_k)+\eta_k$, and
Theorem~\ref{thm:theory-coupling-limit},
\[
  \begin{aligned}
    \mathcal{F}_{\epsilon\delta_k}(\theta^{(k)};t^{(k)})
    &\;\le\;\mathcal{P}_{\delta_k}(t^{(k)})\;\le\;v^\star_{\mathrm{bin}}+\eta_k\\
    &\;=\;v^\star_{I}(\epsilon\delta_k)+\eta_k^{\prime},\\
    \eta_k^{\prime}&:=\eta_k+v^\star_{\mathrm{bin}}-v^\star_{I}(\epsilon\delta_k).
  \end{aligned}
\]
By Lemma~\ref{lem:appendix-magnitude-limit}, $\eta_k^{\prime}\to0$, and $\epsilon\delta_k\to\infty$. Thus
$(\theta^{(k)},t^{(k)})$ are $\eta_k^{\prime}$-minimizers of $\mathcal{F}_{\epsilon\delta_k}$, and
Lemma~\ref{lem:appendix-magnitude-concentration} applied with couplings $\epsilon\delta_k$ gives both conclusions.
\end{proof}
} 

\begin{proof}[Proof of Proposition~\ref{prop:theory-fw-direction}]
  {With additive costs $c_j>0$ and values $v_j:=(\delta/t_j)\,a_j(\theta^\star(t))$, problem~\eqref{eq:theory-relaxed-lp} is the linear program
$\max_{u}\sum_j v_j u_j$ subject to $\sum_j c_j u_j\le B$ and $0\le u_j\le1$. Introducing multipliers
$\tilde\lambda\ge0$ for the budget and $\mu_j,\nu_j\ge0$ for $u_j\ge0$ and $u_j\le1$, the Lagrangian is
$\sum_j v_j u_j-\tilde\lambda(\sum_j c_j u_j-B)+\sum_j\mu_j u_j-\sum_j\nu_j(u_j-1)$, and stationarity in $u_j$
gives $v_j-\tilde\lambda c_j+\mu_j-\nu_j=0$. With complementary slackness $\mu_j u_j=0$ and $\nu_j(u_j-1)=0$:
if $0<u_j<1$ then $\mu_j=\nu_j=0$, so $v_j/c_j=\tilde\lambda$; if $u_j=0$ then $\nu_j=0$ and $\mu_j\ge0$, so
$v_j/c_j\le\tilde\lambda$; if $u_j=1$ then $\mu_j=0$ and $\nu_j\ge0$, so $v_j/c_j\ge\tilde\lambda$ (using $c_j>0$).
Hence $v_j/c_j>\tilde\lambda\Rightarrow u_j=1$ and $v_j/c_j<\tilde\lambda\Rightarrow u_j=0$; dividing by $\delta$, this is the threshold of the proposition with $\lambda:=\tilde\lambda/\delta$, and only coordinates
with $v_j/c_j=\tilde\lambda$ can be fractional. Since $u$ is a vertex of the feasible region of~\eqref{eq:theory-relaxed-lp},
$N$ linearly independent constraints are active at $u$; at most one of them is the budget constraint, so at
least $N-1$ box constraints $u_j\in\{0,1\}$ are active, and at most one coordinate of $u$ is fractional.
}
  \end{proof}

\section{Hyperparameters of \method{}}
\label{sec:hyperparams-comparison}

\subsection{Corner construction and per-layer minima}
\label{sec:corner-construction}
{
This is the procedure of Modification 4 in Section~\ref{sec:algorithm}, with the per-layer minima of Modification 3. Let $f_j$ be the FLOPs saved by removing
structure $j$ alone, and for a mask $s$ with $s_j=0$ let $c_j(s)$ be the FLOPs added by setting $s_j=1$.
At iteration $r$, with $a_j$ and $t_j$ the current values:
\begin{enumerate}
  \item[(i)] In each layer $\ell$, set $s_j=1$ for the $k^{[\ell]}_{\min}(r)$ structures with largest
  $a_j/(t_j f_j)$; call the result $\bar s$.
  \item[(ii)] Sort the remaining structures by $a_j/(t_j\,c_j(\bar s))$ in decreasing order.
  \item[(iii)] Walk down the list, setting $s_j=1$ whenever $F(s)\le p\,F_{\mathrm{tot}}$ still holds, and
  stop when no remaining structure fits.
\end{enumerate}
The costs $c_j(\bar s)$ are computed once, after step (i), and held fixed during step (iii). For the
final vertex, the one the scores reach and the last iteration trains, step (iii) is carried out against
the FLOP count of the deployed network, measured with the same counter as for the baselines
(Torch-Pruning) after removing the pruned structures: structures added last are removed until the count
is within budget, and the ranked list is then walked once more, adding every structure that still fits
under that count. The reported budget is therefore met exactly and filled as tightly as the ranking
allows; the exact count requires building the compact network, a few seconds per evaluation, which is
affordable once per run but not for every candidate of every iteration. The per-layer
minima $k^{[\ell]}_{\min}(r)$ are those of Modification 3 in Section~\ref{sec:algorithm}, with $\rho_r$ decaying
geometrically from $1$ to $0.1$ over the iterations in which a vertex is built. No validation set is used.
}

\paragraph{Structured pruning.}
{
Table~\ref{tab:hparams-structured} lists all hyperparameters of the single annealing loop used in the
structured FLOP-budget experiments on ResNet-56/CIFAR-10 and ResNet-56/CIFAR-100; the ResNet-50/CIFAR-100 runs use the same
values, with the number of exact evaluations in the final-vertex fill capped at $20$. The loop runs $R=20$ iterations; the first
$R-1$ use the coupled objective with the inner-epoch schedule $m_r$ below, and in the last one the scores
have reached a vertex and the loss is minimized on the retained subnetwork. The optimizer, learning-rate
schedule, batch size, loss and weight decay are identical in every iteration, so the loss $\mathcal{L}$ of
the theory includes the weight-decay term throughout. The coupling starts at $\delta_1=5\times10^{-4}$, where the
coupling is negligible next to the loss (at $t_j=p=0.2$ it adds $\delta_1(-\log 0.2)\approx 8\times10^{-4}$
times the squared norm of a group), and grows by $\gamma=1.26$ per iteration to $\delta_{19}\approx0.032$;
by then the scores of the pruned groups are near zero, where $-\log t_j\ge4$, so their weights are driven
to zero while the retained groups, with $t_j$ near one, are barely penalized.

\begin{table}[ht]
  \centering
  \footnotesize
  \caption{Hyperparameters for structured pruning experiments (CIFAR benchmarks, ResNet-56 and ResNet-50).}
  \label{tab:hparams-structured}
  \begin{tabular}{@{}>{\raggedright\arraybackslash}p{0.32\columnwidth}>{\raggedright\arraybackslash}p{0.62\columnwidth}@{}}
    \toprule
    \multicolumn{2}{l}{\textbf{Scores and coupling}} \\
    \midrule
    Coupling function & $-\log t$ \\
    Initial coupling $\delta_1$ & $5 \times 10^{-4}$ \\
    Coupling growth $\gamma$ & $1.26$ per iteration ($\delta_r=\delta_1\gamma^{\,r-1}$, so $\delta_{19}\approx0.032$; cap $100\,\delta_1=0.05$, never reached) \\
    Iterations $R$ & $20$ \\
    FW step size $\alpha_r$ & linear, $0.3 \to 1$ over iterations $1,\ldots,R-1$ \\
    Selection metric & diagonal empirical Fisher, $256$ per-example gradients per iteration \\
    Fisher ridge $\epsilon$ & $10^{-3}\times$ mean Fisher entry \\
    FLOP cost $c_j$ & marginal: FLOPs added by structure $j$ to the per-layer minima (\Cref{sec:corner-construction}) \\
    Per-layer minima & $k^{[\ell]}_{\min}(r) = \max(k_{\mathrm{safe}},\ \mathrm{round}(\rho_r\, p\, N_\ell))$, $k_{\mathrm{safe}}=4$ \\
    $\rho_r$ schedule & geometric, $1.0 \to 0.1$ \\
    \midrule
    \multicolumn{2}{l}{\textbf{Weights, every iteration}} \\
    \midrule
    Inner epochs $m_r$ & $\max(3,\ \mathrm{round}(m_R\, g^{-(R-r)}))$, $m_R=100$, $g=2.82$: $3\,(\times16),\,4,\,13,\,35,\,100$ ($200$ in total) \\
    Weights across iterations & continue (no reset); pruned structures removed in the last iteration \\
    Optimizer & SGD, momentum $0.9$, weight decay $5 \times 10^{-4}$ \\
    Learning rate & cosine $0.01 \to 0$ within each iteration \\
    Batch size & $128$ \\
    Loss & $\xi\,\mathrm{CE} + (1-\xi)\,\mathrm{KD}$ with $\xi=0.3$, distilling from the dense baseline at $T=4$ \\
    \midrule
    \multicolumn{2}{l}{\textbf{Reporting}} \\
    \midrule
    Metric & last-epoch test accuracy \\
    Seeds & $3$ per configuration \\
    \bottomrule
  \end{tabular}
\end{table}
}

\begin{itemize}
  \item The ResNet-56/CIFAR-100 baseline is trained separately with SGD (lr $= 0.1$, Nesterov momentum
    $0.9$, weight decay $5\times10^{-4}$, batch size $128$) and cosine annealing to $0$ over $200$ epochs;
    the ResNet-56/CIFAR-10 and ResNet-50/CIFAR-100 baselines are public checkpoints
    (\Cref{sec:structured-results}).
\end{itemize}

{
\paragraph{ImageNet (ResNet-50).}
\Cref{tab:hparams-imagenet} lists the settings of the ImageNet runs (\Cref{sec:imagenet-results}).
They follow the CIFAR recipe of \Cref{tab:hparams-structured} except for the inner-epoch schedule
($120$ epochs in total), the weight decay and the batch size.  {Each competitor trains the pruned
network for $90$ epochs (SGD, learning rate $0.01$ with cosine decay, momentum $0.9$, weight decay
$10^{-4}$, batch $256$), under cross-entropy or with the distillation loss of \method{}, from the same
pruned checkpoint for both objectives.  Their total epochs are $120$ for GroupSL ($30$ sparse-training
epochs before pruning), about $91$ for HALP/FLOP-T (one selection pass with $30$ pruning events) and
$90$ for Group Taylor and Structured LAMP, which train only after pruning.  \method{}'s total of
$120$ epochs matches GroupSL's, the largest among the competitors, as on CIFAR, where both use
$200$.}

\begin{table}[ht]
  \centering \footnotesize
  \caption{Hyperparameters for ResNet-50/ImageNet at $1.99$\,G.}
  \label{tab:hparams-imagenet}
  \begin{tabular}{@{}>{\raggedright\arraybackslash}p{0.32\columnwidth}>{\raggedright\arraybackslash}p{0.62\columnwidth}@{}}
    \toprule
    \multicolumn{2}{l}{\textbf{Scores and coupling}} \\
    \midrule
    Coupling function            & $-\log t$ \\
    Initial coupling $\delta_1$     & $5\times10^{-4}$ \\
    Coupling growth $\gamma$        & $1.26$ per iteration, no cap \\
    Iterations $R$               & $20$ \\
    FW step size $\alpha_r$      & linear, $0.3\to1$ \\
    Selection metric             & diagonal empirical Fisher, $256$ per-example gradients \\
    FLOP cost                    & marginal \\
    Per-layer minima             & $k^{[\ell]}_{\min}(r)=\max(k_{\mathrm{safe}},\,\mathrm{round}(\rho_r\,p\,N_\ell))$, $k_{\mathrm{safe}}=4$ \\
    $\rho_r$ schedule            & geometric, $1.0\to0.1$ \\
    \midrule
    \multicolumn{2}{l}{\textbf{Weights, every iteration}} \\
    \midrule
    Inner epochs $m_r$           & $\max(2,\,\mathrm{round}(m_R\,g^{-(R-r)}))$, $m_R=60$, $g=3.05$: $2\,(\times17),\,6,\,20,\,60$ ($120$ in total) \\
    Optimizer                    & SGD, momentum $0.9$, weight decay $10^{-4}$ \\
    Learning rate                & cosine $0.01\to0$ within each iteration \\
    Batch size                   & $256$ \\
    Loss                         & $\xi\,\mathrm{CE}+(1-\xi)\,\mathrm{KD}$, $T=4$; $\xi=0.3$ (KD), $\xi=1$ (CE) \\
    \midrule
    \multicolumn{2}{l}{\textbf{Reporting}} \\
    \midrule
    Metric                       & last-epoch top-1 on the $50{,}000$ validation images \\
    Seeds                        & $1$ \\
    \bottomrule
  \end{tabular}
\end{table}
}

{\paragraph{Vision transformers (CIFAR-100).}
\Cref{tab:hparams-vit} lists the settings of the transformer runs (\Cref{sec:vit-results}).  The
dense models are the \texttt{timm} checkpoints \texttt{deit\_tiny\_patch16\_224.fb\_in1k} and
\texttt{vit\_base\_patch16\_224.augreg2\_in21k\_ft\_in1k}, fine-tuned on CIFAR-100 at $224$ pixels.
\method{} runs $R=20$ iterations: on DeiT-Tiny, $19$ selection iterations of $3$ epochs each, except
the last two ($4$ and $5$), for $60$ epochs of selection, followed by a $40$-epoch final iteration
on the selected mask; on ViT-B/16, $19$ iterations of $2$ epochs, except the last two ($3$ each), for
$40$ epochs of selection, followed by a $60$-epoch final iteration.  As on the CNNs, the selection iterations train with SGD; the final iteration uses
AdamW, the optimizer every competitor uses.  The competitors train with the final-iteration
settings throughout: the Torch-Pruning methods prune once and recover for $100$ epochs, and
GroupSL trains with its sparsity regularizer ($10^{-4}$) for $60$ epochs, prunes, and trains for
$40$ more.  Data augmentation and the loss are the same in every iteration and for every method.}

\begin{table*}[t]
  \centering \footnotesize
  \caption{{Hyperparameters for the vision-transformer experiments on CIFAR-100
    (\Cref{tab:deit-cifar100,tab:vit-cifar100}).}}
  \label{tab:hparams-vit}
  \setlength{\tabcolsep}{4pt}
  \begin{tabular}{lll}
    \toprule
     & DeiT-Tiny & ViT-B/16 \\
    \midrule
    \multicolumn{3}{l}{\textbf{Budget and groups}} \\
    \midrule
    Budget (matrix MACs)          & $1/3$ ($0.418$\,G)       & $26.25\%$ ($4.61$\,G) \\
    Prunable groups               & MLP neurons, heads,      & MLP neurons, heads \\
                                  & head-dim slices          & \\
    Embedding width               & fixed                    & fixed \\
    \midrule
    \multicolumn{3}{l}{\textbf{Mask selection (\method{})}} \\
    \midrule
    Coupling function             & $-\log t$                & $-\log t$ \\
    Initial coupling $\delta_1$      & $5\times10^{-4}$         & $2.11\times10^{-3}$ \\
    Coupling growth $\gamma$         & $1.26$                   & $1.26$ \\
    Iterations $R$                & $20$                     & $20$ \\
    Inner epochs $m_r$, $r<R$     & $3\,(\times17),\,4,\,5$  & $2\,(\times17),\,3,\,3$ \\
    FW step size $\alpha_r$       & $0.3\to1$, linear        & $0.3\to1$, linear \\
    $\rho_r$ schedule             & geometric, $1.0\to0.1$   & geometric, $0.99\to0.1$ \\
    $k_{\mathrm{safe}}$ (MLP/heads/slices) & $4/1/4$         & $4/1/$--- \\
    Fisher samples                & $256$                    & $256$ \\
    Optimizer                     & SGD, mom.\ $0.9$, wd $5\times10^{-4}$ & SGD, mom.\ $0.9$, wd $5\times10^{-4}$ \\
    Learning rate                 & $0.01$, cosine per iteration & $3\times10^{-3}$, cosine per iteration \\
    Gradient clipping             & $5.0$                    & none \\
    Attention-scale fold          & yes                      & yes \\
    \midrule
    \multicolumn{3}{l}{\textbf{Final iteration (\method{}) and competitor training}} \\
    \midrule
    Optimizer                     & AdamW, wd $0.05$         & AdamW, wd $0.05$ \\
    Learning rate                 & $10^{-4}$, cosine        & $10^{-4}$, cosine \\
    Warm-up (\method{}/others)    & none                     & $5$/$5$ epochs \\
    Epochs (\method{}/others)     & $40$/$100$               & $60$/$100$ \\
    Gradient clipping             & $5.0$                    & $1.0$ \\
    \midrule
    \multicolumn{3}{l}{\textbf{Data and loss (all iterations, all methods)}} \\
    \midrule
    Loss                          & $0.3\,$CE$\,+\,0.7\,$KD, $T=4$ & CE \\
    Label smoothing               & $0.1$                    & $0.11$ \\
    Mixup / CutMix $\alpha$       & $0.8$ / $1.0$            & $0.2$ / $1.0$ \\
    RandAugment, random erasing   & m9, $0.25$               & m9, $0.25$ \\
    Batch size                    & $256$                    & $256$ \\
    \midrule
    \multicolumn{3}{l}{\textbf{Reporting}} \\
    \midrule
    Metric & \multicolumn{2}{l}{last-epoch top-1 accuracy} \\
    Seeds  & \multicolumn{2}{l}{$1$} \\
    \bottomrule
  \end{tabular}
\end{table*}

  \paragraph{Data splits.}
  {For the structured FLOP-budget experiments there is no validation holdout: every iteration of
  \method{} trains on the full official training set (50,000 images for CIFAR-10 and CIFAR-100, with random
  crop and horizontal flip), and the diagonal Fisher is estimated on a fixed subset of the first 2,560
  training images without augmentation. All reported accuracies are last-epoch accuracies on the standard
  10,000-image test set, which is never used for any decision. The experimental seeds (1, 2, 3) control initialization
  and training randomness.}

\paragraph{Computational resources.}
The CNN and DeiT-Tiny experiments were run on NVIDIA V100 GPUs (32\,GB), one GPU per CIFAR run and two
or four per ImageNet run, and the ViT-B/16 experiments on NVIDIA A100 GPUs (80\,GB).  A $200$-epoch run
of \method{} on ResNet-56/CIFAR-100 takes about $80$ minutes on a single V100; ResNet-56/CIFAR-10 runs
take about the same.

\subsection{Tuning runs with a 200-epoch budget}
\label{sec:hparam-200}
{
This subsection records the tuning runs made after fixing the total training budget of \method{} to
$200$ epochs, the total of GroupSL, the longest-trained competitor (\Cref{tab:competitor-epochs}). All runs use ResNet-56/CIFAR-100 at
the budget stated in each table, the recipe of \Cref{tab:hparams-structured} with the corner construction
of \Cref{sec:corner-construction}, batch size $128$, and $3$ seeds; accuracies are last-epoch test
accuracies, mean $\pm$ standard deviation over seeds. The dense baseline is $72.53\%$. The schedule runs
below used a variant of the recipe in which the retained structures were reset to $\theta^{(0)}$ at every
iteration (``reset''); \Cref{tab:hparam-200-reset} compares that variant with the adopted recipe.  The
cross-entropy rows ($\xi=1$) of these tables come from this tuning batch; the cross-entropy row of
\Cref{tab:resnet56-cifar100} is a separate batch of the same recipe, and the two differ by at most
$0.75$ points, in both directions.

\paragraph{Schedule of inner epochs.}
With $R=20$ iterations, a floor of $3$ epochs per iteration and a total of $200$, the last iteration
necessarily takes a large share of the budget. We compared two schedules of the form
$m_r=\max\big(3,\ \mathrm{round}(m_R\,g^{-(R-r)})\big)$ that both sum to $200$
(\Cref{tab:hparam-200-schedule}). At both budgets the $100$-epoch variant (B) has the higher mean and the smaller spread, and we
adopt it. For reference, the earlier $330$-epoch recipe ($m_r$ from $5$ to $25$ and a
$100$-epoch last iteration) reached $67.78\pm0.03$ at this budget.

\begin{table*}[t]
  \centering
  \footnotesize
  \caption{Inner-epoch schedules with a total budget of $200$ epochs (ResNet-56/CIFAR-100, $3$ seeds; the
  $16.7\%$ rows use $\xi=0.1$, the $20\%$ rows $\xi=0.3$). ``Achieved'' is the FLOP fraction of the compact
  network measured after removal of the pruned structures.}
  \label{tab:hparam-200-schedule}
  \begin{tabular}{llcccccc}
    \toprule
    Schedule & $m_r$ sequence & $m_R$ & $g$ & Total & Target & Achieved & Accuracy (\%) \\
    \midrule
    A & $3\ (\times15),\ 5,\ 10,\ 20,\ 40,\ 80$ & $80$ & $2.0$ & $200$ & $16.7\%$ & $16.84\%$ & $67.09\pm0.20$ \\
    B & $3\ (\times16),\ 4,\ 13,\ 35,\ 100$ & $100$ & $2.82$ & $200$ & $16.7\%$ & $16.86\%$ & $\mathbf{67.15\pm0.05}$ \\
    \midrule
    A & as above & $80$ & $2.0$ & $200$ & $20\%$ & $20.15\%$ & $68.95\pm0.37$ \\
    B & as above & $100$ & $2.82$ & $200$ & $20\%$ & $20.16\%$ & $\mathbf{69.14\pm0.09}$ \\
    \bottomrule
  \end{tabular}
\end{table*}

Each run took about $82$ minutes on one V100. These runs predate the exact budget fill of the final
vertex (\Cref{sec:corner-construction}); their achieved fraction is slightly above the target because the
internal FLOP count omits the layers that are never pruned.

\paragraph{Weight of cross-entropy in the loss.}
The training loss is $\xi\,\mathrm{CE}+(1-\xi)\,\mathrm{KD}$, with $T=4$. We swept $\xi$ with the adopted
recipe at $20\%$ and $10\%$ retained FLOPs (\Cref{tab:hparam-200-xi}). Distillation helps at both
budgets: pure cross-entropy ($\xi=1$) loses more than $3$ points at $20\%$ and about $1$ point at $10\%$.
All mixed losses ($\xi\le0.5$) are within one combined standard deviation of each other at both
budgets, while pure cross-entropy is clearly worse; we adopt $\xi=0.3$ for all experiments.

\begin{table}[ht]
  \centering
  \footnotesize
  \caption{Cross-entropy weight $\xi$ in the loss (ResNet-56/CIFAR-100, $200$ epochs, $3$ seeds, adopted
  recipe). Achieved FLOP fraction at or below the target in every run. The adopted value $\xi=0.3$ is in
  bold.}
  \label{tab:hparam-200-xi}
  \begin{tabular}{lcc}
    \toprule
    $\xi$ & $20\%$ & $10\%$ \\
    \midrule
    $0.1$            & $69.35\pm0.09$ & $61.73\pm0.41$ \\
    $0.2$            & $69.17\pm0.40$ & $61.72\pm0.57$ \\
    $0.3$ (adopted)  & $\mathbf{69.47\pm0.33}$ & $\mathbf{62.31\pm0.78}$ \\
    $0.4$            & $69.58\pm0.26$ & $62.34\pm0.54$ \\
    $0.5$            & $69.31\pm0.28$ & $62.33\pm0.75$ \\
    $1.0$ (pure CE)  & $66.13\pm0.08$ & $61.19\pm0.76$ \\
    \bottomrule
  \end{tabular}
\end{table}

\paragraph{Reset versus no reset, and distillation versus cross-entropy.}
An earlier variant of the recipe reset the retained structures of the current vertex to the baseline
parameters $\theta^{(0)}$ at every iteration and restarted the last iteration from them, so that only the
pruned structures carried weights across iterations. \Cref{tab:hparam-200-reset} compares it with the adopted
recipe, in which all weights continue and the last iteration starts from the loop's own weights with the
pruned structures removed, for both the distillation loss ($\xi=0.3$) and pure cross-entropy ($\xi=1$), at
all four budgets of \Cref{tab:resnet56-cifar100}. With distillation, continuing the weights is better at
every budget, by $0.2$ and $0.6$ points at the two mild budgets and by $1.9$ and $1.7$ points at $12.5\%$ and
$10\%$; under pure cross-entropy reset is ahead at $20\%$ ($66.99$ against $66.13$) and behind at the other
budgets, and distillation matters more without the reset. The adopted recipe is the best cell at every budget.

\begin{table}[ht]
  \centering
  \footnotesize
  \caption{Reset versus continuing weights, with distillation ($\xi=0.3$) or pure cross-entropy
  ($\xi=1$): ResNet-56/CIFAR-100, $200$ epochs, $3$ seeds, achieved FLOP fraction at or below the target in
  every run. The adopted recipe (no reset, $\xi=0.3$) is in bold.}
  \label{tab:hparam-200-reset}
  \setlength{\tabcolsep}{3pt}
  \begin{tabular}{l|cc|cc}
    \toprule
     & \multicolumn{2}{c|}{$\xi=0.3$} & \multicolumn{2}{c}{$\xi=1$} \\
    Target & no reset & reset & no reset & reset \\
    \midrule
    $20\%$   & $\mathbf{69.47}_{\pm0.33}$ & $69.27_{\pm0.28}$ & $66.13_{\pm0.08}$ & $66.99_{\pm0.29}$ \\
    $16.7\%$ & $\mathbf{68.18}_{\pm0.24}$ & $67.55_{\pm0.38}$ & $65.43_{\pm0.16}$ & $65.30_{\pm0.12}$ \\
    $12.5\%$ & $\mathbf{65.25}_{\pm0.60}$ & $63.35_{\pm0.16}$ & $63.02_{\pm0.51}$ & $62.44_{\pm0.21}$ \\
    $10\%$   & $\mathbf{62.31}_{\pm0.78}$ & $60.62_{\pm0.67}$ & $61.19_{\pm0.76}$ & $59.98_{\pm0.86}$ \\
    \bottomrule
  \end{tabular}
\end{table}
}

{
\paragraph{Annealing the coupling.}
The coupling $\delta$ grows geometrically from $\delta_1=5\times10^{-4}$ to $\delta_{19}\approx0.032$. To see
whether the growth matters, we held $\delta$ fixed at either end of this range and at their midpoint for all
iterations, with everything else unchanged, at $20\%$ retained FLOPs (\Cref{tab:hparam-200-delta}). All three
fixed couplings lose between $3.9$ and $7.6$ points. A large fixed coupling shrinks the retained groups from the first
iteration, a small one never separates the pruned groups from the retained ones before the vertex is reached,
and the midpoint does neither well.

\begin{table}[ht]
  \centering
  \footnotesize
  \caption{Fixed versus annealed coupling (ResNet-56/CIFAR-100, $20\%$ retained FLOPs, adopted recipe otherwise,
  $200$ epochs, $3$ seeds, achieved FLOP fraction at or below the target).}
  \label{tab:hparam-200-delta}
  \begin{tabular}{lc}
    \toprule
    Coupling $\delta$ & Accuracy (\%) \\
    \midrule
    fixed $5\times10^{-4}$ & $64.64\pm0.82$ \\
    fixed $0.0163$         & $65.55\pm0.43$ \\
    fixed $0.032$          & $61.87\pm0.84$ \\
    annealed (adopted)     & $\mathbf{69.47\pm0.33}$ \\
    \bottomrule
  \end{tabular}
\end{table}

\paragraph{Uniform versus ramped inner epochs.}
The ramped schedule spends few epochs at the early couplings and most at the last one. Ideally each
iteration would minimize $\mathcal{F}_\delta(\cdot\,;t)$ before $t$ moves, which costs far more than the
budget allows (Modification~1 of \Cref{sec:algorithm}). To see what the ramp gives up, we ran the same recipe with
$m_r$ held constant at $10$, $30$ and $100$ epochs, at $20\%$ retained FLOPs
(\Cref{tab:hparam-200-mr}). At a matched budget of $200$ epochs the ramp is $1.1$ points above the uniform
schedule, so how the epochs are placed matters and not only how many there are. Spending more does keep
helping: $600$ uniform epochs gain $0.3$ points over the ramp and $2000$ gain $0.8$. The last of these is the
closest we can come to minimizing $\mathcal{F}_\delta(\cdot\,;t)$ at every $t$, so the ramped schedule reaches
within $0.8$ points of that limit at a tenth of its cost. We read the gap as the price of the approximation
rather than as a reason to pay ten times the budget for it.

\begin{table}[ht]
  \centering
  \footnotesize
  \caption{Uniform versus ramped inner epochs (ResNet-56/CIFAR-100, $20\%$ retained FLOPs, adopted recipe
  otherwise, $3$ seeds, achieved FLOP fraction at or below the target). The ramped schedule is the adopted
  one, $m_r = 3\ (\times16),\ 4,\ 13,\ 35,\ 100$, and is in bold; the uniform schedules with $600$ and $2000$
  epochs use three and ten times its budget.}
  \label{tab:hparam-200-mr}
  \begin{tabular}{lcc}
    \toprule
    Inner epochs & Total epochs & Accuracy (\%) \\
    \midrule
    uniform $m_r=10$   & $200$  & $68.41\pm0.28$ \\
    uniform $m_r=30$   & $600$  & $69.79\pm0.25$ \\
    uniform $m_r=100$  & $2000$ & $70.25\pm0.33$ \\
    ramped (adopted)   & $200$  & $\mathbf{69.47\pm0.33}$ \\
    \bottomrule
  \end{tabular}
\end{table}
}

\subsection{DepGraph baseline hyperparameters}
\label{sec:depgraph-hparams}
Where we run DepGraph~\citep{Fang2023depgraph} ourselves, we use its official implementation (the
\texttt{Torch-Pruning} library). DepGraph prunes in two stages: a \emph{sparse-learning} stage that
applies a group-norm penalty with a fixed coefficient, scaled for each group by up to $2^{\alpha}=16$
according to its importance rank, so that the least important groups are penalized most, followed by a \emph{fine-tuning} stage on the pruned network. The library ships two separate driver
scripts: \texttt{reproduce/main.py} for CIFAR (and other small datasets), and
\texttt{reproduce/main\_imagenet.py} for ImageNet, with \emph{different} default recipes.
Table~\ref{tab:depgraph-hparams} lists both. On CIFAR the defaults are applied uniformly to every
model/dataset combination---there are no per-model or per-dataset overrides---so the same recipe is
used for ResNet-56/CIFAR-10 and ResNet-56/CIFAR-100. In every case both stages run
a \emph{fixed} number of epochs with no validation-error early stopping; the number of epochs is a
command-line argument, not data-dependent. We use the same batch size ($128$) as DepGraph in all CIFAR
comparisons (Table~\ref{tab:hparams-structured}).

\begin{table}[ht]
  \centering \footnotesize
  \caption{DepGraph baseline hyperparameters, read from its official implementation
    (\texttt{Torch-Pruning}: \texttt{reproduce/main.py} for CIFAR,
    \texttt{reproduce/main\_imagenet.py} for ImageNet) and \citet{Fang2023depgraph}.}
  \label{tab:depgraph-hparams}
  \setlength{\tabcolsep}{4pt}
  \begin{tabular}{@{}>{\raggedright\arraybackslash}p{0.36\columnwidth}>{\raggedright\arraybackslash}p{0.28\columnwidth}>{\raggedright\arraybackslash}p{0.28\columnwidth}@{}}
    \toprule
    Setting & CIFAR & ImageNet \\
    \midrule
    \multicolumn{3}{l}{\textbf{Sparse-learning stage}} \\
    \midrule
    Epochs                              & $100$ (fixed)     & $90$ (fixed) \\
    Importance scaling $\alpha$ (penalty $\times$ up to $2^{\alpha}$) & $4$ & $4$ \\
    Regularization coefficient          & $5\times10^{-4}$  & $1\times10^{-4}$ \\
    \midrule
    \multicolumn{3}{l}{\textbf{Fine-tuning stage}} \\
    \midrule
    Epochs                              & $100$ (fixed)     & $90$ (fixed) \\
    \midrule
    \multicolumn{3}{l}{\textbf{Shared optimization}} \\
    \midrule
    Optimizer                           & SGD, mom.\ $0.9$  & SGD, mom.\ $0.9$ \\
    Learning rate                       & $0.01$            & $0.1$ \\
    LR schedule                         & MultiStep $[60,80]$, $\gamma{=}0.1$ & Step $30$, $\gamma{=}0.1$ \\
    Weight decay                        & $5\times10^{-4}$  & $1\times10^{-4}$ \\
    Batch size                          & $128$             & $32$ / GPU \\
    \midrule
    \multicolumn{3}{l}{\textbf{Termination and reporting}} \\
    \midrule
    Termination                         & fixed epochs; no early stopping & fixed epochs; no early stopping \\
    Reported metric                     & best-epoch top-1 (test) & best-epoch top-1 (val) \\
    \bottomrule
  \end{tabular}
\end{table}

Two details are relevant to a like-for-like comparison. First, weight decay is disabled during the
sparse-learning stage (while the regularizer is active) and applied only during fine-tuning. Second,
DepGraph reports the \emph{best-epoch} accuracy (its \texttt{best\_acc} is updated from
\texttt{eval(model,\,loader)} at every fine-tuning epoch and the maximum is reported), evaluated on the
test set for CIFAR and on the validation set for ImageNet, rather than the last-epoch accuracy. We note
this so that our own reported metric is compared on a consistent footing
(Section~\ref{sec:hyperparams-comparison}).

\subsection{Competitor protocol}
\label{sec:competitor-protocol}
{
The competitor entries in \Cref{tab:resnet56-cifar10-main-competitors,tab:resnet56-cifar100,tab:resnet50-cifar100}
are our own runs, not published numbers. On each benchmark every method starts from the same dense
checkpoint, including its batch-normalization statistics, prunes to the same retained-operation
target, and is measured with the same operation counter, that of \texttt{Torch-Pruning} at a pinned
commit. The prunable structures are those of \method{}: on ResNet-56 the three stage widths and the
$27$ block widths, with the classifier outputs never pruned.

\paragraph{Methods.} GroupSL is DepGraph's group-sparsity pruner~\citep{Fang2023depgraph}. Group
Taylor ranks dependency groups by first-order Taylor importance~\citep{molchanov2019importance} and
Structured LAMP by LAMP scores~\citep{LAMP2021}, both with global dependency-aware pruning.
HALP/FLOP-T is our FLOP-targeted adaptation of HALP~\citep{shen2022halp}: it keeps HALP's
batch-normalization Taylor saliency and its progressive, irreversible selection, and replaces the
latency knapsack with a knapsack over layer widths checked against the exact operation count. On
ResNet-50 we also run Isomorphic pruning~\citep{fang2024isomorphic} and a coupled OSSCAR-style
reconstruction~\citep{meng2024osscar}.

\paragraph{Training.} \Cref{tab:competitor-epochs} lists the epochs. GroupSL trains for $100$
epochs with its group-sparsity penalty under cross-entropy, then prunes progressively; following
the official reproduction it restores the sparse-learning epoch with the best test accuracy, a
test-set model selection that we leave unchanged. Group Taylor computes gradients from $10$
training minibatches at each of up to $100$ pruning steps without updating weights, and LAMP ranks
weights only. HALP/FLOP-T trains for $30$ epochs under cross-entropy at a constant learning rate of
$0.01$, with one pruning event per epoch at target $p^{e/30}$. Every competitor then trains the
pruned network for $100$ epochs with SGD (learning rate $0.01$, momentum $0.9$, weight decay
$5\times10^{-4}$, batch $128$), with the learning rate divided by ten after epochs $60$ and $80$ on
ResNet-56 and cosine decay on ResNet-50. The distillation loss is that of \method{}, $0.3$ CE plus
$0.7$ temperature-scaled KL at $T=4$ from the frozen dense model, but for the competitors it is
applied only to this recovery; GroupSL's sparse learning and HALP's selection epochs use
cross-entropy.

\begin{table}[ht]
  \centering
  \footnotesize
  \caption{Training epochs per method. Selection is training before the pruned architecture is
    fixed; recovery trains the pruned network.}
  \label{tab:competitor-epochs}
  \setlength{\tabcolsep}{4pt}
  \begin{tabular}{l|ccc|c}
    \toprule
    method & select. & recov. & total & KD in \\
    \midrule
    \method{}        & $100$ & $100$ & $200$ & all \\
    GroupSL          & $100$ & $100$ & $200$ & recovery \\
    HALP/FLOP-T      & $30$  & $100$ & $130$ & recovery \\
    Group Taylor     & $0$   & $100$ & $100$ & recovery \\
    Structured LAMP  & $0$   & $100$ & $100$ & recovery \\
    \bottomrule
  \end{tabular}
\end{table}

\paragraph{Budgets.} \method{} trims its final vertex to at most the target. HALP/FLOP-T accepts
only architectures within $1\%$ below the target. GroupSL, Group Taylor and LAMP stop at the first
pruning step that reaches the target and can land below it; on CIFAR-10 Group Taylor retains
$9.2$--$9.3\%$ at the $10\%$ target and $3.9$--$4.5\%$ at the $5\%$ target, and so runs with less
computation than the other methods. On ResNet-50 every method must land within $1\%$ below the
target and keeps at least $\max(4, \mathrm{round}(0.1\,p\,N_\ell))$ channels per group.

\paragraph{HALP on CIFAR-10.} DepGraph's CIFAR-10 checkpoint has $97$ channels whose activations
never become positive, so their HALP saliency is exactly zero. HALP's knapsack keeps a channel only
if it strictly increases the retained saliency, so the first pruning event removes all of them and
reaches $0.893$ of the dense operations, below the first-event targets of every budget except
$5\%$. On this benchmark we therefore let an intermediate event land below its target when no
candidate lies within the tolerance, as HALP itself treats each event's budget as an upper bound.
Later events whose target is already met are skipped, and the final event keeps the $1\%$
tolerance. Wherever a candidate lies within the tolerance the selection is unchanged, so the
CIFAR-100 runs, whose checkpoint has two such channels, are unaffected.
}

\section{Extended Experimental Results}
\label{sec:appendix-experiments}

{\subsection{Full results for the CIFAR benchmarks}
\label{sec:app-full-tables}
\Cref{tab:resnet56-cifar10-main-competitors,tab:resnet56-cifar100,tab:resnet50-cifar100} give the
values plotted in \Cref{fig:resnet56-cifar10,fig:resnet56-cifar10-published,fig:resnet56-cifar100,fig:resnet50-cifar100},
with standard deviations.}

The ResNet-50/CIFAR-100 network uses the CIFAR stem ($3\times3$ convolution, stride $1$, no initial
pooling), starts from a public checkpoint ($80.93\%$ top-1, $23.7$M parameters) and is pruned with the
recipe of \Cref{tab:hparams-structured}; its prunable structures are the four residual widths and
the sixteen bottleneck widths.  \Cref{fig:resnet56-cifar10-published} compares \method{} with the
published ResNet-56/CIFAR-10 results.

\begin{figure}[ht]
  \centering
  \includegraphics[width=0.5\textwidth]{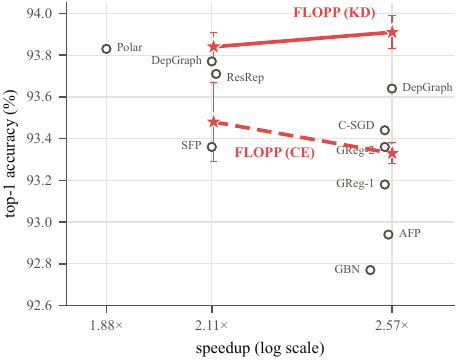}
  \caption{ResNet-56 / CIFAR-10 against the published results of \citet[Table~1]{Fang2023depgraph},
    each under its authors' protocol and none with distillation: \method{} under distillation
    (KD, solid) and cross-entropy (CE, dashed), 3-seed mean $\pm$ standard deviation.}
  \label{fig:resnet56-cifar10-published}
\end{figure}

\begin{table*}[t]
  \centering
  \footnotesize
  \caption{ResNet-56 / CIFAR-10 under both objectives.  DepGraph's released dense checkpoint
    ($93.53\%$).  {All methods prune this checkpoint to the same target and are evaluated with
    the same operation counter; competitor rows are our runs under the same protocol
    (\Cref{sec:competitor-protocol}).  Entries are last-epoch top-1 accuracy, 3-seed mean $\pm$
    standard deviation.  In each column and for each objective, the best entry and every entry
    within one combined standard deviation of it are shown in bold.  The lower panel lists
    published results near $2\times$--$2.6\times$ from \citet[Table~1]{Fang2023depgraph}, each
    obtained under its authors' own protocol.}}
  \label{tab:resnet56-cifar10-main-competitors}
  \setlength{\tabcolsep}{4pt}
  \begin{tabular}{l|c|cccccc}
    \toprule
    method & loss & $47.3\%$ ($2.11\times$) & $38.9\%$ ($2.57\times$) & $33.3\%$ ($3\times$) & $20\%$ ($5\times$) & $10\%$ ($10\times$) & $5\%$ ($20\times$) \\
    \midrule
    \method{}        & KD & $\mathbf{93.84}_{\pm0.07}$ & $\mathbf{93.91}_{\pm0.08}$ & $\mathbf{93.65}_{\pm0.19}$ & $\mathbf{92.68}_{\pm0.27}$ & $\mathbf{90.54}_{\pm0.09}$ & $\mathbf{86.25}_{\pm0.05}$ \\
    GroupSL          & KD & $\mathbf{93.76}_{\pm0.10}$ & $93.35_{\pm0.11}$ & $92.91_{\pm0.08}$ & $90.28_{\pm0.24}$ & $85.15_{\pm0.95}$ & $79.70_{\pm0.81}$ \\
    HALP/FLOP-T      & KD & $\mathbf{93.84}_{\pm0.10}$ & $93.41_{\pm0.35}$ & $93.10_{\pm0.18}$ & $91.15_{\pm0.78}$ & $88.64_{\pm0.18}$ & $84.66_{\pm1.33}$ \\
    Group Taylor     & KD & $\mathbf{93.75}_{\pm0.09}$ & $93.32_{\pm0.07}$ & $92.76_{\pm0.14}$ & $90.22_{\pm0.34}$ & $83.68_{\pm0.95}$ & $73.98_{\pm2.81}$ \\
    Structured LAMP  & KD & $92.90_{\pm0.26}$ & $92.03_{\pm0.17}$ & $91.44_{\pm0.17}$ & $88.84_{\pm0.25}$ & $84.08_{\pm0.21}$ & $75.36_{\pm0.98}$ \\
    \midrule
    \method{}        & CE & $93.48_{\pm0.19}$ & $\mathbf{93.33}_{\pm0.05}$ & $\mathbf{93.39}_{\pm0.20}$ & $\mathbf{91.98}_{\pm0.12}$ & $\mathbf{90.00}_{\pm0.29}$ & $\mathbf{86.26}_{\pm0.07}$ \\
    GroupSL          & CE & $\mathbf{93.78}_{\pm0.03}$ & $\mathbf{93.31}_{\pm0.24}$ & $92.52_{\pm0.09}$ & $90.50_{\pm0.20}$ & $85.04_{\pm0.25}$ & $80.26_{\pm1.36}$ \\
    HALP/FLOP-T      & CE & $93.26_{\pm0.09}$ & $92.49_{\pm0.42}$ & $92.33_{\pm0.21}$ & $90.27_{\pm0.55}$ & $88.27_{\pm0.20}$ & $84.00_{\pm0.04}$ \\
    Group Taylor     & CE & $93.41_{\pm0.13}$ & $93.03_{\pm0.15}$ & $92.52_{\pm0.25}$ & $90.31_{\pm0.24}$ & $84.21_{\pm0.64}$ & $74.72_{\pm2.81}$ \\
    Structured LAMP  & CE & $92.46_{\pm0.06}$ & $91.93_{\pm0.12}$ & $91.17_{\pm0.06}$ & $89.22_{\pm0.40}$ & $84.01_{\pm0.16}$ & $77.02_{\pm0.35}$ \\
    \bottomrule
  \end{tabular}

  \vspace{6pt}
  \setlength{\tabcolsep}{3.5pt}
  \begin{tabular}{l|cccccccccc}
    \toprule
    published & Polar & SFP & DepGraph & ResRep & GBN & C-SGD & GReg-1 & GReg-2 & AFP & DepGraph \\
    speed up & $1.88\times$ & $2.11\times$ & $2.11\times$ & $2.12\times$ & $2.51\times$ & $2.55\times$ & $2.55\times$ & $2.55\times$ & $2.56\times$ & $2.57\times$ \\
    \midrule
    top-1 & $93.83$ & $93.36$ & $93.77$ & $93.71$ & $92.77$ & $93.44$ & $93.18$ & $93.36$ & $92.94$ & $93.64$ \\
    \bottomrule
  \end{tabular}
\end{table*}

\begin{table*}[t]
  \centering
  \footnotesize
  \caption{{ResNet-56 / CIFAR-100 under both objectives.  Self-trained dense baseline
    $72.53\%$.  All methods prune the same dense model to the same target and are evaluated with
    the same operation counter.  Entries are last-epoch top-1 accuracy, 3-seed mean $\pm$
    standard deviation; competitor numbers are our runs under the same protocol.  HALP/FLOP-T is a FLOP-targeted
    adaptation and was run under cross-entropy only.  In each column and for each objective, the best entry and every
    entry within one combined standard deviation of it are shown in bold.}}
  \label{tab:resnet56-cifar100}
  \setlength{\tabcolsep}{5pt}
  \begin{tabular}{l|c|cccc}
    \toprule
    method & loss & $20\%$ ($5\times$) & $16.7\%$ ($6\times$) & $12.5\%$ ($8\times$) & $10\%$ ($10\times$) \\
    \midrule
    \method{}        & KD & $\mathbf{69.47}_{\pm0.33}$ & $\mathbf{68.18}_{\pm0.24}$ & $\mathbf{65.25}_{\pm0.60}$ & $\mathbf{62.31}_{\pm0.78}$ \\
    GroupSL          & KD & $66.80_{\pm0.83}$ & $65.37_{\pm0.31}$ & $61.98_{\pm1.02}$ & $59.78_{\pm0.95}$ \\
    Group Taylor     & KD & $57.95_{\pm2.42}$ & $53.45_{\pm2.87}$ & $43.53_{\pm6.38}$ & $38.90_{\pm7.40}$ \\
    Structured LAMP  & KD & $52.58_{\pm0.66}$ & $49.53_{\pm0.34}$ & $41.73_{\pm0.52}$ & $38.58_{\pm0.08}$ \\
    \midrule
    \method{}        & CE & $\mathbf{66.58}_{\pm0.18}$ & $\mathbf{65.34}_{\pm0.35}$ & $\mathbf{63.10}_{\pm0.41}$ & $\mathbf{60.44}_{\pm0.60}$ \\
    GroupSL          & CE & $64.85_{\pm1.06}$ & $63.68_{\pm0.28}$ & $61.02_{\pm0.84}$ & $58.31_{\pm1.74}$ \\
    HALP/FLOP-T      & CE & $62.58_{\pm1.55}$ & $60.01_{\pm0.60}$ & $57.71_{\pm0.43}$ & $52.28_{\pm0.50}$ \\
    Group Taylor     & CE & $58.27_{\pm2.35}$ & $54.10_{\pm2.60}$ & $45.51_{\pm4.83}$ & $41.87_{\pm5.29}$ \\
    Structured LAMP  & CE & $53.91_{\pm0.17}$ & $51.05_{\pm0.41}$ & $45.06_{\pm0.51}$ & $41.44_{\pm0.54}$ \\
  \bottomrule
  \end{tabular}
\end{table*}

\begin{table*}[t]
  \centering
  \footnotesize
  \caption{{ResNet-50 / CIFAR-100 under both objectives.  Dense checkpoint $80.93\%$
    ($1305$M MACs, $23.7$M parameters).  All methods prune the same dense model to the same
    target and are evaluated with the same operation counter.  Entries are last-epoch top-1
    accuracy, 3-seed mean $\pm$ standard deviation; competitor numbers are our runs under the same protocol.  In each column and for each objective, the best entry and every entry within one combined standard
    deviation of it are shown in bold.}}
  \label{tab:resnet50-cifar100}
  \setlength{\tabcolsep}{5pt}
  \begin{tabular}{l|c|cccc}
    \toprule
    method & loss & $50\%$ ($2\times$) & $30\%$ ($3.3\times$) & $20\%$ ($5\times$) & $10\%$ ($10\times$) \\
    \midrule
    \method{}        & KD & $\mathbf{81.18}_{\pm0.09}$ & $\mathbf{80.84}_{\pm0.16}$ & $\mathbf{80.40}_{\pm0.15}$ & $\mathbf{78.97}_{\pm0.08}$ \\
    HALP/FLOP-T      & KD & $\mathbf{81.17}_{\pm0.17}$ & $\mathbf{80.73}_{\pm0.08}$ & $\mathbf{80.37}_{\pm0.32}$ & $\mathbf{79.14}_{\pm0.26}$ \\
    Coupled OSSCAR   & KD & $\mathbf{81.03}_{\pm0.19}$ & $80.51_{\pm0.07}$ & $79.94_{\pm0.15}$ & $78.65_{\pm0.15}$ \\
    Isomorphic       & KD & $80.86_{\pm0.29}$ & $79.97_{\pm0.31}$ & $78.74_{\pm0.12}$ & $75.54_{\pm0.11}$ \\
    GroupSL          & KD & $\mathbf{81.13}_{\pm0.16}$ & $78.77_{\pm0.16}$ & $71.61_{\pm0.41}$ & $65.22_{\pm0.52}$ \\
    Group Taylor     & KD & $80.98_{\pm0.09}$ & $79.41_{\pm0.27}$ & $77.07_{\pm0.10}$ & $73.58_{\pm0.18}$ \\
    Structured LAMP  & KD & $80.29_{\pm0.24}$ & $78.48_{\pm0.06}$ & $76.11_{\pm0.11}$ & $72.59_{\pm0.13}$ \\
    \midrule
    \method{}        & CE & $\mathbf{80.69}_{\pm0.12}$ & $\mathbf{80.17}_{\pm0.11}$ & $\mathbf{79.84}_{\pm0.19}$ & $\mathbf{78.51}_{\pm0.31}$ \\
    HALP/FLOP-T      & CE & $80.43_{\pm0.20}$ & $79.88_{\pm0.11}$ & $\mathbf{79.60}_{\pm0.19}$ & $\mathbf{78.48}_{\pm0.11}$ \\
    Coupled OSSCAR   & CE & $80.30_{\pm0.21}$ & $\mathbf{79.99}_{\pm0.37}$ & $79.22_{\pm0.27}$ & $77.99_{\pm0.03}$ \\
    Isomorphic       & CE & $80.18_{\pm0.28}$ & $79.28_{\pm0.30}$ & $77.79_{\pm0.28}$ & $74.16_{\pm0.48}$ \\
    GroupSL          & CE & $\mathbf{80.32}_{\pm0.36}$ & $76.65_{\pm0.80}$ & $69.84_{\pm0.29}$ & $62.31_{\pm0.61}$ \\
    Group Taylor     & CE & $80.13_{\pm0.07}$ & $78.47_{\pm0.20}$ & $76.11_{\pm0.06}$ & $72.03_{\pm0.27}$ \\
    Structured LAMP  & CE & $79.61_{\pm0.22}$ & $77.45_{\pm0.42}$ & $75.23_{\pm0.61}$ & $71.37_{\pm0.71}$ \\
    \bottomrule
  \end{tabular}
\end{table*}

\subsection{Global budget versus uniform per-layer allocation}
\label{sec:app-alloc-ablation}
{
\method{} optimizes one FLOP budget over all groups, so its oracle can move compute between
layers. Per-layer pruners, including the Frank--Wolfe methods of \citet{zimmer2025compression}
and \citet{roux2025don}, instead fix the amount removed from every layer. To measure what the
global budget contributes, we restrict \method{} to that allocation and change nothing else.
\method{}-uniform keeps the same fraction of every group, fixed before the loop and filled one
structure at a time to the same whole-model operation count, and its oracle keeps the top-ranked
structures within each group rather than across groups. The feasible set is still the convex
hull of binary masks, so the coupling schedule, the distillation loss, the $200$-epoch budget
and the operation counter are unchanged. \Cref{tab:alloc-ablation} reports both at the four
budgets of \Cref{tab:resnet56-cifar100}. The global budget is ahead at every budget, by $2.6$
points at $20\%$ retained FLOPs and $4.4$ at $10\%$, and the gap widens as compression rises.
The difference is set during selection rather than recovery: at the end of the loop, before the
pruned structures are removed, the global arm is already three to five points ahead. Where the
budget goes is visible in the masks: at $20\%$ the global arm keeps $44$ of the $64$ stage-3
residual channels against $29$ under the uniform rule, and holds most stage-1 and stage-2 block
widths at the per-layer minimum of $4$. That minimum is a hyperparameter of the recipe
(\Cref{tab:hparams-structured}), so part of the global allocation is fixed by it rather than
chosen; we have not varied it here.

\begin{table}[ht]
  \centering
  \footnotesize
  \setlength{\tabcolsep}{3pt}
  \caption{\method{} with its global FLOP budget versus \method{}-uniform, the same loop
  restricted to a uniform per-group allocation (ResNet-56/CIFAR-100, distillation, adopted
  recipe, $200$ epochs, $3$ seeds, last-epoch top-1, mean $\pm$ standard deviation). Every run
  meets its budget under the same operation counter.}
  \label{tab:alloc-ablation}
  \begin{tabular}{lccc}
    \toprule
    Retained FLOPs & global budget & uniform & Gap \\
    \midrule
    $20\%$   & $\mathbf{69.47\pm0.33}$ & $66.86\pm0.61$ & $2.6$ \\
    $16.7\%$ & $\mathbf{68.18\pm0.24}$ & $65.28\pm0.28$ & $2.9$ \\
    $12.5\%$ & $\mathbf{65.25\pm0.60}$ & $62.15\pm0.44$ & $3.1$ \\
    $10\%$   & $\mathbf{62.31\pm0.78}$ & $57.91\pm0.41$ & $4.4$ \\
    \bottomrule
  \end{tabular}
\end{table}
}

\subsection{Value of iterative mask selection}
\label{sec:magnitude-comparison}
{\Cref{tab:iterative-selection} isolates the iterative selection on ResNet-56/CIFAR-10 with
distillation.  With a single selection step, \method{} reduces to one-shot pruning with the Fisher
saliency, the Optimal Brain Damage criterion with the Fisher in place of the
Hessian~\citep{LeCun1989,theis2018fisher}: the structures are ranked once and the pruned network
is trained for $100$ epochs, as in \method{}.  This one-shot Fisher pruning is already strong at
high compression, about $10$ points above the first-order Group Taylor score at $20\times$, but
level with it at $5\times$, where HALP/FLOP-T, which prunes gradually during training, is ahead of
it.  With the same score, oracle and recovery, the annealed loop of $19$ selection steps adds
$2.4$ points at $20\times$ and $3.5$ at $5\times$: the second-order score and gradual selection
both contribute, and \method{} combines them.}

\begin{table}[ht]
  \centering \footnotesize
  \caption{{ResNet-56/CIFAR-10 with distillation: one-shot against iterative selection.  3-seed
    mean $\pm$ standard deviation, last-epoch top-1; every method trains the pruned network for
    $100$ epochs.}}
  \label{tab:iterative-selection}
  \setlength{\tabcolsep}{4pt}
  \begin{tabular}{l|cc}
    \toprule
    method & $20\%$ ($5\times$) & $5\%$ ($20\times$) \\
    \midrule
    Group Taylor (one-shot) & $90.22_{\pm0.34}$ & $73.98_{\pm2.81}$ \\
    one-shot Fisher (1 step) & $89.22_{\pm1.01}$ & $83.86_{\pm0.52}$ \\
    HALP/FLOP-T (gradual) & $91.15_{\pm0.78}$ & $84.66_{\pm1.33}$ \\
    \method{} ($19$ steps) & $\mathbf{92.68}_{\pm0.27}$ & $\mathbf{86.25}_{\pm0.05}$ \\
    \bottomrule
  \end{tabular}
\end{table}